\documentclass{article}
\usepackage{arxiv}

\usepackage[utf8]{inputenc}
\usepackage[T1]{fontenc}
\usepackage{url}
\usepackage{graphicx}
\usepackage[numbers]{natbib}
\usepackage{caption}
\usepackage{amsmath}
\usepackage{amssymb}
\usepackage{amsthm}
\usepackage{thm-restate}   % restate theorems verbatim in the appendix
\usepackage{booktabs}
\usepackage{nicefrac}
\usepackage{microtype}
\usepackage{xcolor}
\usepackage[most]{tcolorbox}
\usepackage{adjustbox}
\usepackage{placeins}
\usepackage{needspace}  % \FloatBarrier keeps appendix floats within their subsection  % max width=\linewidth for wide tables
\providecommand{\std}[1]{{\,\scriptsize\textcolor{black!55}{$\pm$#1}}}
\newcommand{\proofin}[1]{ (proof in \cref{#1})}  % pointer printed in the main text only
\usepackage{algorithm}
\usepackage{algorithmic}
\usepackage{hyperref}
\usepackage{etoc}          % appendix table of contents
\usepackage[capitalize,noabbrev,nameinlink]{cleveref}
\usepackage{doi}

\hypersetup{
  colorlinks=true,
  linkcolor=blue!50!black,
  citecolor=blue!50!black,
  urlcolor=blue!50!black,
  pdftitle={From Collapse to Composition: Canonical Generators for Weight-Space Merging},
  pdfauthor={Sawan Kumar, Souvik Chakraborty},
}

\newcommand{\R}{\mathbb{R}}
\newcommand{\E}{\mathbb{E}}
\newcommand{\N}{\mathcal{N}}
\newcommand{\tr}{\operatorname{tr}}

\theoremstyle{definition}
\newtheorem{definition}{Definition}
\theoremstyle{plain}
\newtheorem*{apptheorem}{Theorem} % unnumbered appendix-only results

\tcbset{resultbox/.style={breakable, enhanced, colback=gray!5, frame hidden, boxrule=0pt, arc=1pt, left=4pt, right=4pt, top=1pt, bottom=3pt, before skip=8pt, after skip=8pt}}
\tcolorboxenvironment{theorem}{resultbox}
\tcolorboxenvironment{proposition}{resultbox}
\tcolorboxenvironment{lemma}{resultbox}
\tcolorboxenvironment{corollary}{resultbox}
\tcolorboxenvironment{apptheorem}{resultbox}

\title{From Collapse to Composition:\\ Canonical Generators for Weight-Space Merging}
\renewcommand{\shorttitle}{From Collapse to Composition}
\renewcommand{\headeright}{}
\renewcommand{\undertitle}{}

\makeatletter
\newcommand{\@noticestring}{41st AAAI Conference on Artificial Intelligence (AAAI 2027).}
\renewcommand{\maketitle}{%
  \par
  \begingroup
    \renewcommand{\thefootnote}{\fnsymbol{footnote}}
    \long\def\@makefntext##1{\parindent 1em\noindent\hbox to 1.8em{\hss $\m@th ^{\@thefnmark}$}##1}
    \thispagestyle{empty}
    \@maketitle
    \@thanks
    \@notice
  \endgroup
  \setcounter{footnote}{0}
  \let\maketitle\relax
  \let\thanks\relax
}
\makeatother
\date{}

\author{
  Sawan Kumar\thanks{Corresponding author.} \\
  Department of Applied Mechanics \\
  Indian Institute of Technology Delhi \\
  New Delhi, India \\
  \texttt{sawan.kumar@am.iitd.ac.in}
  \And
  Souvik Chakraborty \\
  Department of Applied Mechanics and \\
  Yardi School of Artificial Intelligence \\
  Indian Institute of Technology Delhi \\
  New Delhi, India \\
  \texttt{souvik@iitd.ac.in}
}

\begin{document}

\maketitle
\etocdepthtag.toc{mainbody}

\begin{abstract}
Independently trained generative models are difficult to combine in weight space: direct parameter averaging can collapse sample diversity even when every constituent model accurately represents the data distribution. We introduce Canonical Linear-Residual Generators (CLRGs), a parameterization that anchors independent models to a shared Gaussian optimal-transport reference and represents learned corrections in common functional coordinates. Because CLRG is affine in its trainable residual parameters, weight averaging is pointwise identical to function averaging, and we show that this affinity is also necessary. We identify the underlying failure of conventional generator merging as transport-map non-identifiability: marginal generative objectives determine the output distribution but not the coupling between latent noise and generated samples, so independent runs can learn equally valid yet poorly correlated maps. We prove that individually optimal generators can average to a degenerate distribution, and we derive an exact variance identity that links diversity preservation to pairwise map correlation. Combined with the gap between weight and function averages, this identity yields a lower bound on the diversity retained by weight averages of nonlinear models, which explains why fine-tunes of a shared 133M-parameter generator merge while independently trained networks do not. Across MNIST, CIFAR-10, and FFHQ latent generators, CLRG merges preserve both precision and recall, whereas conventional generators and post-hoc alignment baselines collapse. CLRG also supports one-round aggregation under structured heterogeneity and provides a data-free measure of functional disagreement for choosing between averaging and mixture composition. 

\end{abstract}

\section{Introduction}

\begin{figure*}[t]
\centering
\includegraphics[width=\textwidth]{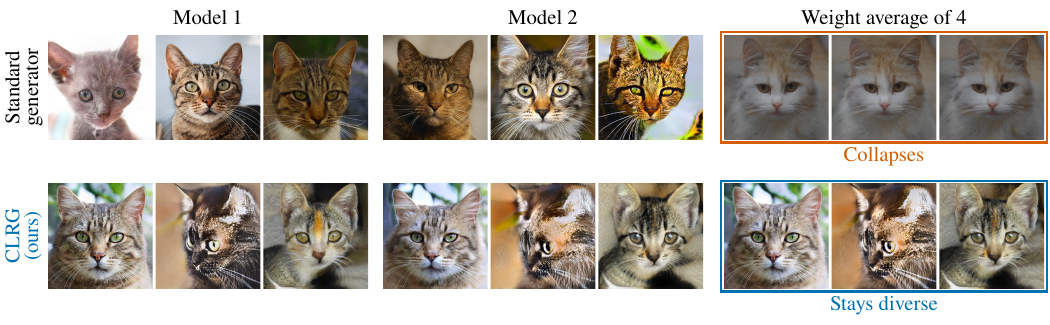}
\caption{Weight averages of four independently trained generators on shared noise (AFHQ-cat). \emph{Top:} Standard generators map the same noise to different samples, and their weight average collapses to a single blurred image. \emph{Bottom:} CLRG members agree sample by sample, and their weight average remains sharp and diverse (\cref{thm:exact}).}
\label{fig:hero}
\end{figure*}

Weight averaging is the aggregation primitive behind model soups \citep{wortsman2022soups}, which combine independently fine-tuned checkpoints, and federated learning, which combines client updates into a shared global model \citep{guha2019one,zhang2022dense,liu2025one}. For discriminative networks, independently trained models can often be averaged once permutation symmetries are quotiented away \citep{ainsworth2023git}. Generative models behave very differently: averaging generators trained from scratch typically produces a washed-out, low-diversity output rather than a working model (\cref{fig:hero}). Existing model-merging work largely avoids this difficulty by considering fine-tunes of a shared pretrained parent \citep{wortsman2022soups}. In this paper, we ask why independently trained generators resist merging and how they can be made mergeable.

A common explanation attributes this failure to permuted hidden units, but this account is incomplete. A generative objective constrains the output distribution but not which noise vector maps to which output. Independent runs can therefore represent the same distribution through different couplings between noise and data: the transport map is non-identifiable. We call this residual freedom a gauge freedom in the map. Permutation alignment cannot remove this freedom, because it acts on symmetries of the weights, whereas the ambiguity lives in noise space and survives any relabeling of hidden units.

We quantify this obstruction through two results. First, two individually optimal generators that exactly reproduce the target distribution can have a function average concentrated at a single point (\cref{thm:collapse}). Second, for a $k$-way function average of generators with common mean and equal variance, the variance of the average is exactly $(1+(k-1)\bar\rho)/k$ times that of a member, where $\bar\rho$ is the pairwise correlation between centered maps under shared noise (\cref{thm:law}). Correlation therefore determines the regime. Near one, variance is preserved as in bagging \citep{breiman1996bagging}, and near zero it falls to $1/k$, as observed for independent runs. Negative correlation produces even stronger cancellation, up to collapse to a point mass. This identity concerns variance preservation rather than generative quality, and we validate it without free parameters (\cref{tab:law}). Combined with the parameterization gap $\Delta_{\mathrm{param}}$ between weight and function averages, the identity gives a certified floor on the diversity a weight average keeps (\cref{cor:floor}). The floor also explains when nonlinear models merge: fine-tunes of a shared 133M-parameter generator remain strongly correlated and retain their diversity under weight averaging, whereas independently trained networks do not (\cref{sec:drift}).

The law shows that mergeable generators must agree as functions, not merely as distributions. We enforce this through a Canonical Linear-Residual Generator (CLRG) comprising a deterministic Gaussian optimal-transport reference, a frozen feature map generated from a public seed, and a trainable per-class linear head (\cref{fig:schematic}). The reference anchors all runs to a common transport, while the shared features provide common functional coordinates. Because the generator is affine in its head, averaging heads is pointwise identical to averaging generator functions (\cref{thm:exact}). Under a common optimum with uncorrelated client errors, the expected excess objective of the average also decreases at rate $1/k$ (\cref{prop:bagging}). This construction removes the gauge freedom but does not guarantee recovery of the target distribution, which depends on the residual representation. Moreover, averaging is not always appropriate: clients estimating the same function benefit from averaging, whereas clients representing conflicting modes should be composed as a mixture (\cref{thm:mixture}). CLRG distinguishes these cases without sharing data because its public feature covariance makes head distance equal to generator-function distance (\cref{thm:kmetric}). This yields a data-free averaging-versus-mixture rule and enables one-round federated composition under structured non-IID partitions (\cref{fig:phase}). We do not claim a guarantee for arbitrary federated heterogeneity.

\noindent Our contributions are threefold:
\begin{enumerate}
\item \textbf{Diagnosis and quantitative law.} We identify transport-map non-identifiability as the obstruction to merging generators, prove that two optimal generators can average to a point mass, and derive an exact variance identity that spans the range from bagging to collapse, together with a diversity floor for weight averages of nonlinear models.
\item \textbf{Canonical mergeable parameterization.} We introduce CLRG, for which weight averaging is pointwise identical to function averaging, and show that affinity in the trained parameters is necessary for this. Under a common optimum with uncorrelated client errors, the expected excess objective falls as $1/k$.
\item \textbf{Aggregation under heterogeneity.} We characterize when averaging or mixing is appropriate, derive a function distance computable from transmitted heads alone, and demonstrate one-round composition under structured non-IID partitions.
\end{enumerate}

Throughout, our claims concern one-step generators trained with a marginal (MMD-type) objective in fixed latent spaces. CLRG models are mergeable by construction for parties that share a public specification (feature seed, per-class statistics), whereas arbitrary pretrained models are not.

\section{Related Work}

\textbf{Model merging and alignment.} Weight averaging of fine-tuned models (soups \citep{wortsman2022soups}, task arithmetic \citep{ilharco2023editing}, Fisher-weighted \citep{matena2022merging} and interference-aware merging \citep{yadav2023ties}) assumes a shared pretrained parent, which implicitly fixes the gauge; we address the from-scratch regime, in which the gauge must be fixed by construction. For independently trained classifiers, permutation alignment \citep{ainsworth2023git} and optimal-transport neuron matching \citep{singh2020fusion} restore linear mode connectivity and repair merging, but no neuron alignment can remove the noise-reparameterization gauge of generators (\cref{sec:permutation}). Routes to mergeable generators fall into three groups: post-hoc alignment after training \citep{ainsworth2023git,jordan2023repair,avrahami2022gancocktail}, shared-parent merging that inherits coupling from a common pretrained model \citep{wortsman2022soups,biggs2024diffusionsoup,shah2024ziplora,chen2025iteris,wei2026ssrmerge}, and coupling built into the parameterization, as in CLRG. In all three, the map correlation $\bar\rho$ and the parameterization gap $\Delta_{\mathrm{param}}$ bound the collapse (\cref{cor:floor}).

\textbf{Federated and one-shot learning of generative models.} Federated GAN training \citep{rasouli2020fedgan} needs many communication rounds and degrades under non-IID data, whereas CLRG gives an exact one-round merge with per-class composition. The closest multi-round generative baselines are federated VAEs: FissionVAE \citep{hu2025fissionvae} and FedVAE, a VAE \citep{kingma2014auto} trained with FedAvg \citep{mcmahan2017communication}. We compare against both in \cref{sec:mixing}. One-shot federated learning \citep{guha2019one, liu2025one} also targets the single-round regime, but distills the client ensemble \citep{lin2020ensemble} into a global model through generated or proxy data, which adds a second training stage limited by the distillation data. Our route is single-stage, operates in weight space, and is exact. At matched budget, the distilled student has higher EMD and loses most of its recall, whereas the CLRG merge improves on both (\cref{tab:deploy}). When averaging is inapplicable, we use the count-weighted mixture, which is the ensemble that one-shot methods start from but without the lossy distillation step. A distance computed from the weights alone decides when this mixture is needed.

\textbf{Optimal transport and random features.} Brenier maps and the Bures--Wasserstein geometry \citep{brenier1991polar, peyre2019computational} supply our canonical reference, and random-feature models \citep{rahimi2007random} supply the mergeable residual. CLRG combines the two into a single mergeable parameterization.

\section{Problem Setup and the Generative Merging Barrier}

We first formalize how $k$ generators can be combined and show that a marginal objective leaves the noise-to-sample map undetermined (\cref{sec:setup}). We then show that this freedom alone can collapse an average, quantify how much diversity survives, and explain why permutation alignment cannot remove it (\cref{sec:variance-law,sec:permutation}).

\subsection{Aggregation Operators and Map Non-Identifiability}
\label{sec:setup}

Let $\gamma=\N(0,I_m)$ be the noise measure on $\R^m$ and let samples lie in $\R^d$, either pixel space or the latent space of a pretrained autoencoder \citep{kingma2014auto}. A class-conditional one-step generator is a map $G_\theta:\R^m\times[C]\to\R^d$; a sample of class $c$ is $G_\theta(\varepsilon,c)$ with $\varepsilon\sim\gamma$. Its per-class marginal (push-forward) is $\mu_{\theta,c}:=(G_\theta(\cdot,c))_\#\gamma$, and $\nu_c$ is the target distribution of class $c$. Training uses a marginal-only objective $\mathcal L(\theta)=\sum_c \mathcal D(\mu_{\theta,c},\nu_c)$, with $\mathcal D$ a multi-bandwidth squared Maximum Mean Discrepancy \citep{gretton2012kernel,dziugaite2015training}. Our analysis requires only that the objective constrain the class-wise marginals.

Given $k$ generators $\theta_1,\dots,\theta_k$ of identical architecture, three aggregation operators must be distinguished. The weight average is a single network with averaged parameters, and the pointwise function average averages the outputs under shared noise:
\begin{equation}
G_{\bar\theta},\ \ \bar\theta=\tfrac1k\textstyle\sum_i\theta_i,
\qquad
\bar G_{\mathrm{fun}}(\varepsilon,c)=\tfrac1k\textstyle\sum_i G_{\theta_i}(\varepsilon,c).
\label{eq:averages}
\end{equation}
The mixture instead draws one model at random and samples from it, so its marginal is the average of the member marginals. For a nonlinear network these operators differ, and we call the discrepancy between the two averages
\[
\Delta_{\mathrm{param}}^2:=\E_{\varepsilon,c}\big\|G_{\bar\theta}(\varepsilon,c)-\bar G_{\mathrm{fun}}(\varepsilon,c)\big\|_2^2 ,
\]
the parameterization gap. Our results on averaged maps concern $\bar G_{\mathrm{fun}}$; they transfer to $G_{\bar\theta}$ exactly when this gap vanishes and approximately when it is small (\cref{cor:floor}).

A generator is more than its marginal: it also fixes which noise vector maps to which output. Writing $\sigma_c^2:=\E_{x\sim\nu_c}\|x-\mu_c\|_2^2$ for the target variance of class $c$, we quantify how two generators differ as maps by the scale-normalized map distance between their centered maps $\tilde G_\theta:=G_\theta-\E_{\varepsilon}G_\theta$,
\begin{equation}
D(\theta,\theta';c)^2=\frac{\E_{\varepsilon\sim\gamma}\big\|\tilde G_\theta(\varepsilon,c)-\tilde G_{\theta'}(\varepsilon,c)\big\|_2^2}{\sigma_c^2},
\label{eq:map-distance}
\end{equation}
averaged over classes. $D=0$ means identical maps, and uncorrelated maps with the same marginal give $D^2=2$.

Square-integrable generators form a Hilbert space $\mathcal H=L^2(\gamma;\R^d)$ with inner product
\begin{equation}
\langle f,g\rangle:=\E_{\varepsilon\sim\gamma,\,c}\,\langle f(\varepsilon,c),g(\varepsilon,c)\rangle,\qquad \|f\|^2=\langle f,f\rangle .
\label{eq:l2ip}
\end{equation}
In $\mathcal H$ the centered maps are vectors, the map correlation $\rho$ of \cref{sec:variance-law} is their cosine, and the map distance \eqref{eq:map-distance} is the chord length $D^2=2(\sigma^2/\sigma_c^2)(1-\rho)$, i.e.\ $2(1-\rho)$ when the member variance equals the data variance. The collapse below concerns averages of nearly orthogonal vectors in $\mathcal H$, and the remedy of \cref{sec:canonical-generators} restricts generators to an affine subspace of $\mathcal H$ through a fixed point $R$.

The marginal loss does not determine which map a run selects, because reparameterizing the noise in a way that preserves $\gamma$ leaves the generated distribution unchanged. Formally, fix a target $\nu$, drop the class index, and let $\Gamma=\{\tau:\tau_\#\gamma=\gamma\}$ be the $\gamma$-preserving reparameterizations. Then
\begin{equation}
G_\#\gamma=\nu\ \ \Longrightarrow\ \ (G\circ\tau)_\#\gamma=\nu\quad\text{for all }\tau\in\Gamma,
\label{eq:gauge}
\end{equation}
so $\Gamma$ acts from the right on the solution set $\mathcal F(\nu)=\{G:G_\#\gamma=\nu\}$. When $m=d$ and the maps are invertible, this action is transitive, so $\mathcal F(\nu)$ is a single $\Gamma$-orbit. The loss is constant on this orbit, so the transport map is an unidentified gauge degree of freedom that is selected by the optimization trajectory rather than by the data.

\subsection{Collapse and the Variance Law}
\label{sec:variance-law}
Weight-space merging can fail for two distinct reasons. Independently trained generators may implement weakly aligned maps even when their marginals coincide, which we call the functional-alignment gap, and the weight average may differ from the function average (the parameterization gap). We first show that the functional-alignment gap alone can force collapse, even for the idealized function average, and then combine both gaps in a single bound (\cref{cor:floor}).

\begin{tcolorbox}[resultbox]
\begin{restatable}[Collapse of averaged optimal generators]{theorem}{thmcollapse}
\label{thm:collapse}
Let $\gamma=\N(0,I_d)$ and let $\nu$ be any non-degenerate target that is centrally symmetric about its mean (w.l.o.g.\ $0$), with a well-defined Brenier map $T=\nabla\psi$, $T_\#\gamma=\nu$ \citep{brenier1991polar}. Then $G_1:=T$ and $G_2:=T\circ(-\mathrm{id})$ both attain the optimum of any marginal discrepancy whose minimum is reached exactly when the generated and target distributions coincide, and their convex averages $G_\alpha=\alpha G_1+(1-\alpha)G_2$ satisfy
\[
G_{\alpha\#}\gamma=\text{law of }|2\alpha-1|X,\quad X\sim\nu;\qquad G_{1/2}\equiv 0.
\]
In particular, the midpoint average collapses to a single point (the mean), losing $W_1(\delta_0,\nu)=\E\|X\|>0$, and every nontrivial $\alpha$ is strictly suboptimal.
\end{restatable}
\end{tcolorbox}

\noindent\emph{Proof sketch.} Central symmetry and uniqueness of the Brenier map make $T$ odd, so $G_\alpha=(2\alpha-1)T$ (full proof in \cref{app:collapse}).
The two generators are statistically identical yet send each noise vector to opposite target points, so marginal optimality alone does not imply mergeability.

\begin{tcolorbox}[resultbox]
\begin{restatable}[Collapse--bagging variance identity]{theorem}{thmlaw}
\label{thm:law}
Let $G_1,\dots,G_k$ share a common mean $\mu$ and total variance $\sigma^2=\E\|G_i(\varepsilon)-\mu\|^2$, and define the pairwise map correlation $\rho_{ij}=\E\langle G_i(\varepsilon)-\mu,\ G_j(\varepsilon)-\mu\rangle/\sigma^2$ under shared noise $\varepsilon$. Then the pointwise function average $\bar G_{\mathrm{fun}}=\frac1k\sum_i G_i$ satisfies the exact identity
\[
\frac{\E\|\bar G_{\mathrm{fun}}(\varepsilon)-\mu\|^2}{\sigma^2}=\frac{1+(k-1)\bar\rho}{k},
\qquad \bar\rho=1-\frac{\sigma_c^2}{\sigma^2}\,\frac{\bar D^2}{2},
\]
where $\bar\rho=\binom{k}{2}^{-1}\!\sum_{i<j}\rho_{ij}$ and $\bar D^2$ is the mean squared map distance \eqref{eq:map-distance}. \proofin{app:law}
\end{restatable}
\end{tcolorbox}

\noindent\emph{Proof sketch.} Expanding the squared norm of the centered average gives $k$ diagonal terms equal to $\sigma^2$ and $k(k-1)$ off-diagonal terms with mean $\bar\rho\,\sigma^2$.

The law holds for weight averages exactly when $\Delta_{\mathrm{param}}=0$; otherwise, \cref{cor:floor} bounds what a weight average keeps.

\begin{tcolorbox}[resultbox]
\begin{restatable}[Diversity floor for weight averages]{corollary}{corfloor}
\label{cor:floor}
Under the assumptions of \cref{thm:law}, let $\Delta_{\mathrm{param}}$ be the parameterization gap. Then
\[
\sigma_{\mathrm{wt}}:=\big(\E\|G_{\bar\theta}(\varepsilon)-\mu\|^2\big)^{1/2}\;\ge\;\sigma\sqrt{\tfrac{1+(k-1)\bar\rho}{k}}-\Delta_{\mathrm{param}},
\]
so the weight average cannot collapse whenever the right-hand side is positive. For CLRG, $\Delta_{\mathrm{param}}=0$ and the bound holds with equality. \proofin{app:law}
\end{restatable}
\end{tcolorbox}

\begin{tcolorbox}[resultbox]
\begin{restatable}[Parameterization gap]{proposition}{propgap}
\label{prop:gap}
If $\theta\mapsto G_\theta\in L^2(\gamma)$ is $C^1$ and its Jacobian $J_\theta:=\partial_\theta G_\theta$ is $M$-Lipschitz on $\mathrm{conv}\{\theta_1,\dots,\theta_k\}$, then
\[
\Delta_{\mathrm{param}}\;\le\;\frac M2\cdot\frac1k\sum_{i=1}^k\|\theta_i-\bar\theta\|^2 .
\]
\proofin{app:law}
\end{restatable}
\end{tcolorbox}

The bound vanishes for CLRG ($M=0$), is small for fine-tunes of a shared parent (\cref{sec:drift}), and is vacuous for independently trained networks, which lie far apart in parameter space.

\subsection{Why Permutation Alignment Is Insufficient}
\label{sec:permutation}

The functional-alignment gap is distinct from the permutation mismatch studied in classifier merging \citep{entezari2022role,ainsworth2023git}. Permutation alignment acts on neuron correspondences, whereas \cref{thm:collapse} admits generators with identical neuron correspondence but opposite noise couplings; aligning hidden units therefore cannot remove the transport-map non-identifiability. Empirically, independently trained generators attain comparable marginal quality yet remain far apart as maps (\cref{tab:mapdist}). Post-hoc alignment does not repair their merge either: Git Re-Basin \citep{ainsworth2023git} recovers little of the lost variance, and REPAIR \citep{jordan2023repair} restores EMD but not recall (\cref{tab:rebasin}).

\section{Canonical Mergeable Generators}
\label{sec:canonical-generators}
In this section, we construct a generator family that closes both gaps of \cref{sec:variance-law} and show how it decides between averaging and mixing.

\begin{figure*}[t]
\centering
\includegraphics[width=\textwidth]{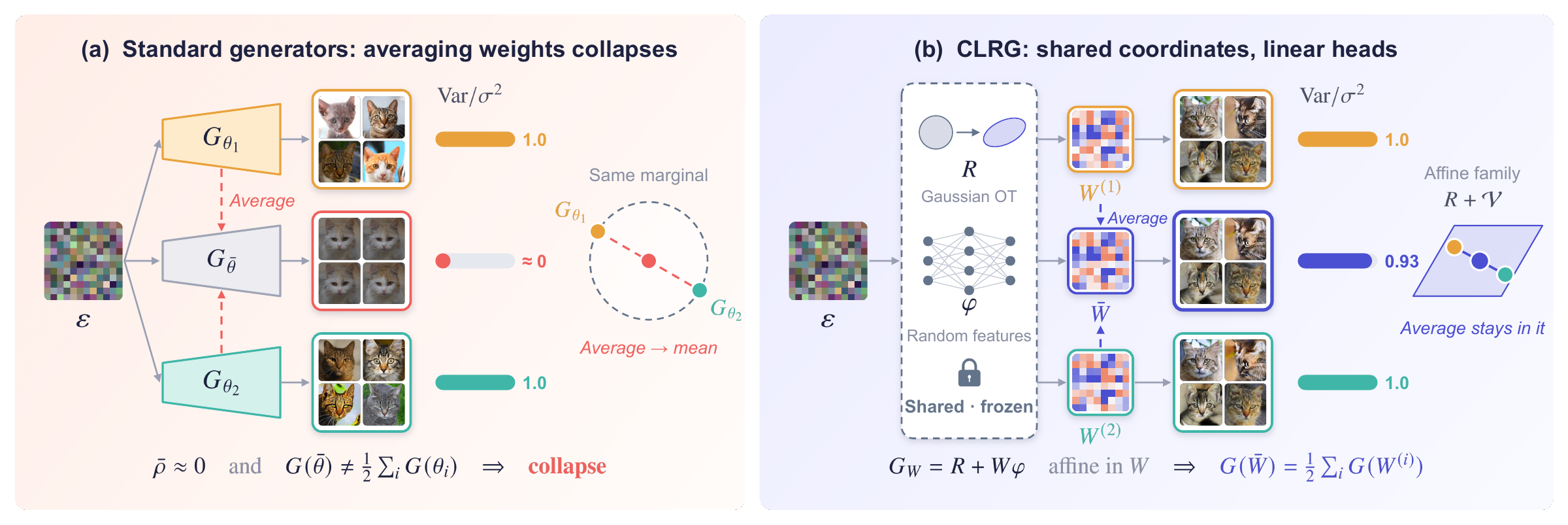}
\caption{Merging independently trained generators. \textbf{(a)}~Standard generators learn nearly uncorrelated maps, so their weight average collapses toward the mean. \textbf{(b)}~CLRG shares a reference $R$ and frozen features $\phi$ and trains only a linear head $W$, so averaging heads averages the generators exactly.}
\label{fig:schematic}
\end{figure*}
\subsection{Design Requirements and Canonicalization}
\label{sec:design}

The two gaps of \cref{sec:variance-law} impose two requirements on a generator family. R1 (functional alignment): independent runs must place their learned corrections in shared functional coordinates, so the same noise vector receives compatible outputs and $\bar\rho$ is near one. R2 (aggregation fidelity): the parameter average must realize the pointwise function average, i.e.\ $\Delta_{\mathrm{param}}^2=0$. R1 is met by a shared canonical reference and R2 by linearity, and treating them separately allows us to establish each exactly. Satisfying R1 requires removing the gauge freedom of \cref{sec:setup} before training, by committing every party to one representative of each orbit.

\begin{definition}[Canonicalization and the reference-anchored family]
\label{def:canon}
A \emph{canonicalizer} is a map $R$ that assigns to each class a single generator $R(\cdot,c)$, computed from public per-class statistics and therefore independent of any party's seed. The associated \emph{reference-anchored family} is
\[
\mathcal G_R=\big\{\,G:\ G(\cdot,c)=R(\cdot,c)+N(\cdot,c)\,\big\},
\]
with the residual $N$ zero at initialization, so that every member equals the shared $R$ before training and differs from it only through a learned $N$.
\end{definition}

We use two canonicalizers, both determined by the per-class moments $(\mu_c,\Sigma_c)$. The diagonal-affine reference $R(\varepsilon,c)=\mu_c+\operatorname{diag}(\Sigma_c)^{1/2}\varepsilon$ matches means and marginal variances. The Gaussian-OT (Bures) reference
\[
R(\varepsilon,c)=\mu_c+(\Sigma_c+\lambda I)^{1/2}\varepsilon
\]
uses a small ridge $\lambda>0$ to stabilize the matrix square root (\cref{app:details}). For $\lambda=0$, it is the Brenier optimal-transport map from $\gamma$ to $\N(\mu_c,\Sigma_c)$ \citep{brenier1991polar,bhatia2019bures,peyre2019computational}. Among all maps realizing that Gaussian marginal, it is the unique monotone (gradient-of-convex) one, which is the precise sense in which it canonicalizes the orbit. Moreover, $\N(\mu_c,\Sigma_c)$ is the Gaussian closest to $\nu_c$ in $\mathrm{KL}(\nu_c\,\|\,q)$, obtained by moment matching.

Committing to this reference substantially reduces the cross-seed map distance (\cref{tab:mapdist}). It also bounds the damage of any merge: under bounded head and feature norms, the averaged residual stays in a bounded $L^2(\gamma)$ ball around $R$ (\cref{app:safety}). Proximity guarantees a floor on quality but not retention, which additionally requires the residual itself to be mergeable (R2).

\subsection{The Canonical Linear-Residual Generator}
\label{sec:clrg}

CLRG instantiates $\mathcal G_R$ with the Bures reference, a frozen feature map, and a linear head (\cref{fig:schematic}b):
\begin{equation}
G_W(\varepsilon,c)=\underbrace{\mu_c+(\Sigma_c+\lambda I)^{1/2}\varepsilon}_{\text{Bures reference }R}+\;W_c\,\phi(\varepsilon,c) ,
\label{eq:clrg}
\end{equation}
where $\phi(\cdot,c):\R^m\to\R^p$ is a fixed random feature map \citep{rahimi2007random}, a two-layer ReLU network with a frozen class embedding drawn from a public seed. The head $W=\{W_c\}$, $W_c\in\R^{d\times p}$, is the only trainable parameter and is zero-initialized. Since $R$, $\phi$, and the public moments $(\mu_c,\Sigma_c)$ are shared, parties differ only in $W$. Client $i$ fits its available heads by
\[
\widehat W^{(i)}\in\arg\min_W\sum_{c:\,n_{i,c}>0}\tfrac{n_{i,c}}{n_i}\,\widehat{\mathcal D}\big((G_W(\cdot,c))_\#\gamma,\ \widehat\nu_{i,c}\big),
\]
with $\widehat{\mathcal D}$ the empirical multi-bandwidth squared MMD.

\paragraph{The model class is an affine subspace.}
Freezing $\phi$ makes the map $W\mapsto G_W$ linear. In the Hilbert space $\mathcal H$ of \cref{eq:l2ip},
\begin{gather}
\mathcal G=\{G_W:W_c\in\R^{d\times p}\}=R+\mathcal V,\notag\\
\mathcal V=\big\{(\varepsilon,c)\mapsto W_c\phi(\varepsilon,c):\,W_c\in\R^{d\times p}\big\},
\label{eq:subspace}
\end{gather}
is an affine subspace of $\mathcal H$, and $W\mapsto G_W$ is a linear bijection onto it. Two facts follow. First, a convex combination of heads is again a head and maps to the convex combination of the corresponding generators, so weight averaging is function averaging. Second, the $L^2(\gamma)$ geometry of $\mathcal V$ pulls back to the head coordinates through the feature Gram $K_c=\E_\varepsilon[\phi(\varepsilon,c)\phi(\varepsilon,c)^{\!\top}]$, so $W\mapsto G_W$ is an isometry onto $\mathcal G$ in the $K$-metric. The first fact makes merging exact; the second, developed in \cref{sec:compatibility}, makes functional disagreement readable from the weights. We state the first precisely, together with a converse showing that linearity is necessary.

\begin{tcolorbox}[resultbox]
\begin{restatable}[Exact merging, and its necessity]{theorem}{thmexact}
\label{thm:exact}
Let $\theta\mapsto G_\theta=R+N_\theta$ be a residual parameterization that is continuous in $\theta$.
\textup{(a)} If $G_\theta$ is affine in $\theta$, as CLRG \eqref{eq:clrg} is in $W$, then for all $\alpha_i\ge0$ with $\sum_i\alpha_i=1$ and all $\theta_1,\dots,\theta_k$,
\[
G_{\sum_i\alpha_i\theta_i}(\varepsilon,c)=\sum_i\alpha_i\,G_{\theta_i}(\varepsilon,c)
\qquad\text{pointwise.}
\]
\textup{(b)} Conversely, if for one fixed $\alpha\in(0,1)$ (for example $\alpha=\tfrac12$) the identity $G_{\alpha\theta+(1-\alpha)\theta'}=\alpha G_\theta+(1-\alpha)G_{\theta'}$ holds for all pairs $\theta,\theta'$, then $\theta\mapsto G_\theta$ is affine.\proofin{app:exact}
\end{restatable}
\end{tcolorbox}

Part~(a) gives exact weight--function equivalence ($\Delta_{\mathrm{param}}^2=0$), and the shared reference promotes functional alignment (R1). Since CLRG also carries no permutation symmetry in $W$, no alignment step is needed. Consequently, IID heads can be averaged to reduce estimation error, and structured non-IID class experts compose in one round via $W_c^{\mathrm{merge}}=\sum_i n_{i,c}W_c^{(i)}\big/\sum_i n_{i,c}$, i.e., class-wise FedAvg weighting \citep{mcmahan2017communication}. For parameterizations that are not affine, merging is only approximate and is governed by \cref{cor:floor} and \cref{prop:gap}.

\begin{tcolorbox}[resultbox]
\begin{restatable}[Variance reduction under a common optimum]{proposition}{propbagging}
\label{prop:bagging}
Assume the client estimators concentrate around a common local minimizer $W^\star$ of the shared population objective, $W^{(i)}=W^\star+\xi_i$ with $\E\xi_i=0$ and $\operatorname{Cov}(\operatorname{vec}\xi_i)=\Sigma_\xi$. If the population objective $L$ is $C^3$ near $W^\star$, with Hessian $H\succ0$ and bounded third derivatives, then
\[
\E\big[L(\bar W)\big]-L(W^\star)=\tfrac12\tr\!\Big(H\Big[\tfrac1k\Sigma_\xi+\big(1-\tfrac1k\big)C_\xi\Big]\Big)+R_3,
\qquad C_\xi=\tfrac{1}{k(k-1)}\sum_{i\neq j}\E\big[\operatorname{vec}\xi_i\,\operatorname{vec}\xi_j^{\top}\big],
\]
with $|R_3|\le\tfrac16\sup\|\nabla^3 L\|\,\E\|\bar\xi\|^3$. The $1/k$ rate requires uncorrelated client errors ($C_\xi=0$); correlated errors leave a floor $\tfrac12(1-\tfrac1k)\tr(HC_\xi)$. \proofin{app:bagging}
\end{restatable}
\end{tcolorbox}

Because the reference, features and training distribution are shared, IID clients optimize a common population objective. \Cref{prop:bagging} applies to this regime and is not an unconditional guarantee. Empirically, merged EMD closely follows $a+b/k$ as members are added (\cref{fig:kscaling}), and with 64 members precision increases with $k$ at fixed recall (\cref{fig:kmergelaw}).

Freezing the features costs no quality at matched budget (\cref{fig:width}). The quality comes from the trained head rather than the reference. With privatized moments, the reference alone is poor, yet the merged model retains its quality (\cref{tab:privacy}). The protocol provides data locality rather than end-to-end differential privacy: only the moments are privatized, and trained heads can leak membership \citep{shokri2017membership}.

\subsection{Compatibility-Aware Aggregation}
\label{sec:compatibility}

Exact function averaging does not make averaging correct in every case. When heterogeneous clients pull the same head toward conflicting maps, \cref{thm:collapse} applies to the heads and averaging collapses toward the mean (\cref{tab:modesplit}). In this case, a mixture is the appropriate composition.

\begin{tcolorbox}[resultbox]
\begin{restatable}[Mixture composition under heterogeneous clients]{proposition}{propmixture}
\label{thm:mixture}
Let clients $i=1,\dots,k$ hold $n_i$ samples from $p_i$ ($n=\sum_i n_i$) and train generators with marginals $\hat p_i$. The count-weighted mixture (sample $i$ with probability $n_i/n$, then draw from $G_i$) has marginal exactly $\sum_i(n_i/n)\hat p_i$, which estimates the pooled distribution $\sum_i(n_i/n)p_i$ in one communication round. \proofin{app:operator}
\end{restatable}
\end{tcolorbox}

Mixing preserves the modes that averaging destroys, whereas averaging reduces estimation noise at rate $1/k$, which mixing does not. The one-round aggregator therefore averages within groups that share an optimum and mixes across the rest, provided the two can be told apart without exchanging data. For general networks, weight distances carry no functional meaning across the gauge orbit, whereas for CLRG the isometry of \cref{eq:subspace} turns them into function distances.

\begin{tcolorbox}[resultbox]
\begin{restatable}[Head distance equals feature-space function distance]{lemma}{lemkmetric}
\label{thm:kmetric}
With shared frozen features $\phi$ and $K_c=\E_\varepsilon[\phi(\varepsilon,c)\phi(\varepsilon,c)^{\!\top}]$, and $\Delta W_c=W_c^{(i)}-W_c^{(j)}$,
\[
\big\|G_{W^{(i)}}(\cdot,c)-G_{W^{(j)}}(\cdot,c)\big\|_{L^2(\varepsilon)}^2
=\tr\!\big[\Delta W_c\,K_c\,\Delta W_c^{\!\top}\big].
\]
Equivalently, $W\mapsto G_W$ is an isometry from the head space with inner product $\langle A,B\rangle_{K}=\sum_c\tr(A_c K_c B_c^{\!\top})$ onto $\mathcal G\subset L^2(\gamma)$.\proofin{app:operator}
\end{restatable}
\end{tcolorbox}

Because $K_c$ is public, clients compute pairwise function distances from heads alone. The equality is exact, and only the clustering threshold, set by a data-free largest-gap rule, is empirical. Mode-split pairs are clearly separated from matched IID shards in this distance (\cref{fig:overlap}).

\section{Experiments}
\label{sec:experiments}

We test whether CLRG merges retain what their members learn, why they do, and when averaging should give way to mixing. We evaluate on autoencoder latents of MNIST \citep{lecun1998gradient} and CIFAR-10 \citep{krizhevsky2009learning} ($d\in\{6,64,128\}$), FFHQ \citep{karras2019style} ($d=256$) and ImageNet-100 \citep{deng2009imagenet} with SD-VAE latents \citep{rombach2022high} ($d=1024$). Each arm has 8--16 independently trained runs, and merge statistics are mean $\pm$ std over bootstrapped $k$-subsets. Because EMD alone can reward collapse, we also report precision and recall (P, R) \citep{kynkaanniemi2019improved}, the generated-to-real variance ratio (Var), and FID \citep{heusel2017gans} computed with clean-FID \citep{parmar2022aliased}. Retention is the fraction of a single model's improvement over the reference that the merge preserves. Details are in \cref{app:details,app:tables}.

\subsection{Retaining Learning Under Merging}
\label{sec:retain}

With the same data and reference, only CLRG retains learning when merged (\cref{tab:money}). The merged Standard generator collapses, with full precision and no recall, and the variant with a trained hidden layer falls back to the reference. The CLRG merge, in contrast, improves on its own members. The last two differ only in whether the features are frozen, so the gain is attributable to the parameterization.

\begin{table}[t]
\caption{Merging $k=4$ independently trained generators (CIFAR latents, $d=128$; reference EMD 77.20). Bold: best non-collapsed merge.}
\label{tab:money}
\centering
\small
\begin{tabular}{lrrrrrr}
\toprule
Method ($d{=}128$) & P$\uparrow$ & R$\uparrow$ & Var & Endpoint$\downarrow$ & Merged$\downarrow$ & Retention (\%)$\uparrow$ \\
\midrule
Standard generator & 1.000\std{0.000} & 0.000\std{0.000} & 0.00 & 74.54\std{0.22} & 117.73\std{0.09} & $-$1535\std{54} \\
Bures, trained-hidden & 0.421\std{0.007} & \textbf{0.712}\std{0.004} & 1.01 & 73.02\std{0.25} & 78.05\std{0.09} & $-$20\std{2} \\
\midrule
CLRG (ours) & \textbf{0.610}\std{0.006} & 0.630\std{0.004} & 0.93 & 75.41\std{0.22} & \textbf{72.77}\std{0.07} & \textbf{249}\std{7} \\
\bottomrule
\end{tabular}

\end{table}

On FFHQ (\cref{tab:deploy}), CLRG is the only single merged model that retains both precision and recall. An output ensemble of four models has lower recall, and distilling it into one model loses most of the recall. A shared initialization attains the lowest EMD but collapses when merged, a failure that EMD alone would not reveal. Relative to the free Bures reference, CLRG trades some recall for precision at equal pixel FID, and merging more models extends this trade (\cref{tab:ffhqref}). On decoded CIFAR images, the merge improves FID over both its members and the reference in every evaluated merge (\cref{tab:fid,tab:fidsep}). Post-hoc alignment does not close the gap. Git Re-Basin, REPAIR and GAN-Cocktail-style fine-tuning \citep{avrahami2022gancocktail} all yield far lower recall than CLRG (\cref{tab:rebasin,tab:repair}). In every setting, a client transmits only its linear head (\cref{tab:params}).

\begin{table*}[t]
\caption{Deployment choices on FFHQ ($d=256$, 5 runs per arm, matched budget; FID on decoded images; mean $\pm$ std over 4-model merges). Bold: best; underline: second best, excluding the reference and collapsed merges (recall $<0.05$).}
\label{tab:deploy}
\centering
\small
\begin{adjustbox}{max width=\linewidth}
\begin{tabular}{lrrrrrrr}
\toprule
Method & P$\uparrow$ & R$\uparrow$ & Var & Endpoint EMD$\downarrow$ & Merge EMD$\downarrow$ & FID$\downarrow$ & Params \\
\midrule
Bures reference (free anchor) & 0.309 & 0.725 & 1.00 & --- & 52.02 & 19.20 & 0 \\
\midrule
Standard generator, indep. init & 1.000\std{0.000} & 0.000\std{0.000} & 0.00 & 54.53\std{0.98} & 51.64\std{0.01} & --- & 0.28M \\
Standard generator, shared init & 0.864\std{0.008} & 0.008\std{0.003} & 0.70 & 54.39\std{0.95} & 42.91\std{0.11} & 32.18\std{0.44} & 0.28M \\
Frozen trunk + linear & 0.917\std{0.007} & 0.000\std{0.000} & 0.52 & 69.75\std{1.12} & 47.72\std{0.20} & --- & 0.28M \\
Output ensemble (4 std) & \underline{0.438} & \underline{0.345} & 1.00 & --- & \underline{53.46} & \textbf{17.85}\std{0.19} & 4$\times$0.28M \\
Distilled ensemble & 0.423 & 0.066 & 1.01 & --- & 55.53 & 21.32 & 0.28M (2-stage) \\
\midrule
CLRG (ours, $w{=}2048$) & \textbf{0.446}\std{0.002} & \textbf{0.613}\std{0.002} & 0.95 & 53.47\std{0.22} & \textbf{49.97}\std{0.03} & \underline{19.00}\std{0.16} & 0.52M \\
\bottomrule
\end{tabular}

\end{adjustbox}
\end{table*}

\subsection{Mechanism and Ablations}
\label{sec:mechanism}

The variance law holds without free parameters (\cref{tab:law}). Although the three families range from uncorrelated to highly correlated maps, the variance of their function average matches \cref{thm:law} in each case. For CLRG the weight average coincides with this function average (\cref{thm:exact}), whereas for Standard generators it falls below the law because $\Delta_{\mathrm{param}}>0$. Averaging any single layer of independently trained networks already removes most of the variance, so the collapse is not confined to one layer (\cref{tab:partial}).

\begin{table}[t]
\caption{Validation of \cref{thm:law} (FFHQ, $d=256$, $k=4$): predicted and measured variance of the function average under shared noise.}
\label{tab:law}
\centering
\small
\begin{tabular}{lccc}
\toprule
Method & Measured $\bar\rho$ & Pred.\ Var & Meas.\ Var \\
\midrule
Standard generator, indep.\ init & $+0.000$ & 0.250 & 0.250 \\
Standard generator, shared init & $+0.259$ & 0.444 & 0.444 \\
\midrule
CLRG (ours) & $+0.908$ & 0.931 & 0.931 \\
\bottomrule
\end{tabular}
\end{table}

Ablations identify the components that matter (\cref{tab:ablation}). Different feature seeds across parties, or a nonlinear head, make the merge worse than the reference, so the shared frozen basis and the linear head carry mergeability. The reference mainly controls quality. On CIFAR, diagonal and mean-only references merge as well as Bures, whereas on FFHQ the full Bures reference is needed for precision. Removing the reference altogether substantially reduces the merged variance (\cref{tab:refablation}). Sharing random seeds is no substitute. On FFHQ, Standard generators that share initial weights, noise and minibatch order still collapse (\cref{tab:seeds}).

\subsection{Beyond the Model Class: Merging at 133M}
\label{sec:drift}

\Cref{cor:floor} and \cref{prop:gap} predict that nonlinear models merge when they share a parent. We fine-tune a 133M-parameter one-step ImageNet generator (Drifting-B \citep{deng2026drifting}) on AFHQ cats \citep{choi2020starganv2} with four clients holding disjoint data (\cref{tab:drift}). The fine-tunes remain highly correlated with a small parameterization gap, so the floor certifies most of the spread; a single weight average keeps all of it and matches centralized training in FID. When each client holds one cat type, the individual clients are biased toward their own type, and their average restores the population mix. Without a shared parent, the coupling vanishes. Separately trained public StyleGAN2 generators \citep{karras2020ada} are uncorrelated, and their weight average collapses (\cref{tab:contrast}). Tangent updates \citep{ortizjimenez2023tangent} of the same backbone merge exactly, at a substantial cost in FID (\cref{tab:tangent}). CLRG provides the same exactness without requiring a shared parent.

\begin{table}[t]
\caption{Weight averages of four fine-tunes of a 133M-parameter generator (Drifting-B, AFHQ cats) on IID or non-IID client shards.}
\label{tab:drift}
\centering
\small
\begin{tabular}{lrrrrrr}
\toprule
Cat generator (Drifting-B, one parent) & FID ($n{=}1000$) & FID ($n{=}5000$) & $\bar\rho$ & $\Delta_{\mathrm{param}}/\sigma$ & Floor & Kept \\
\midrule
Pretrained parent & 67.18 & 59.15 & --- & --- & --- & --- \\
\multicolumn{7}{l}{\emph{IID clients (4)}} \\
Clients (mean $\pm$ std) & 31.54\std{0.41} & --- & --- & --- & --- & --- \\
Weight average of the 4 clients & 31.49 & 24.04 & 0.980 & 0.050 & 0.943 & 1.000 \\
Centralized training & 31.87 & 24.44 & --- & --- & --- & --- \\
\multicolumn{7}{l}{\emph{Non-IID clients (4, one cat type each)}} \\
Clients (mean $\pm$ std) & 39.68\std{4.99} & --- & --- & --- & --- & --- \\
Weight average of the 4 clients & 33.78 & 26.22 & 0.880 & 0.118 & 0.836 & 0.993 \\
\bottomrule
\end{tabular}

\end{table}

\subsection{Averaging versus Mixing under Heterogeneity}
\label{sec:mixing}

Exact per-class composition enables one-round federated learning under the structured heterogeneity typical of cross-silo settings \citep{kairouz2021advances,huang2022cross}. Class-disjoint runs use the moments of the full split, and the other runs use local moments; sharing moments requires one setup round (secure aggregation, or a DP release of $n_c$, $\sum x$, $\sum xx^\top$). With five clients holding disjoint class pairs, a single count-weighted round recovers the centralized improvement, comparable to three rounds of FedAvg and well above uniform averaging or the best single client (\cref{tab:federated}). Against multi-round federated VAEs, one CLRG round outperforms FissionVAE \citep{hu2025fissionvae} and FedVAE during their first five rounds; FissionVAE overtakes it only after 10--20 rounds, each of which transmits more than the single CLRG round (\cref{fig:fission}).

\begin{table}[t]
\caption{One-round non-IID federated learning (5 clients, disjoint class pairs, $d=64$, 3 replications): fraction of the centralized improvement over the reference recovered. Bold: best; underline: second best (reference and centralized rows not ranked).}
\label{tab:federated}
\centering
\small
\begin{tabular}{lcc}
\toprule
Method & Rounds & Residual retention$\uparrow$ \\
\midrule
Reference only (no training) & 0 & 0\% \\
Best single client & --- & 28\%\std{5} \\
Uniform average (ablation) & 1 & 59\%\std{10} \\
FedAvg, matched compute & 3 & \textbf{114\%}\std{29} \\
Pooled / centralized (upper bound) & --- & 100\% \\
\midrule
Count-weighted merge (ours) & 1 & \underline{101\%}\std{24} \\
\midrule
\multicolumn{3}{l}{\emph{Robustness (one round):}} \\
disjoint singletons ($k{=}10$) & 1 & 111\% \\
2 experts per class ($k{=}20$) & 1 & 199\% \\
Dirichlet($\alpha{=}0.3$), $k{=}10$, shared moments & 1 & 262\%\std{13} \\
\bottomrule
\end{tabular}
\end{table}

\begin{figure*}[t]
\centering
\includegraphics[width=\textwidth]{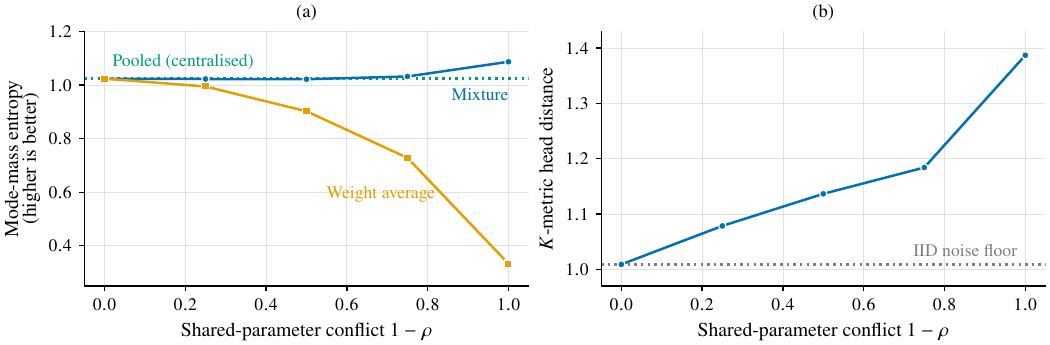}
\caption{Averaging versus mixing as client conflict grows ($d=64$, 3 clients; overlap $\rho=1$ gives IID shards and $\rho=0$ one mode per client). (a)~Mode entropy of the weight average and the count-weighted mixture after one round. (b)~$K$-metric distance between client heads (\cref{thm:kmetric}).}
\label{fig:phase}
\end{figure*}

When clients conflict, averaging is the wrong operator, and the $K$-metric detects this from the weights. If each of three clients holds one mode of every class, the one-round average collapses onto a single mode, whereas the count-weighted mixture matches centralized training (\cref{tab:modesplit}). As the shards move from IID to full conflict (\cref{fig:phase}), the average degrades monotonically while the mixture remains at the centralized level. Meanwhile, the inter-client $K$-distance rises above its IID floor, and a decision rule based on it stays close to the oracle choice between averaging and mixing (\cref{fig:overlap}).

\section{Conclusion}

Merging from-scratch generators is blocked by two separable gaps: independent runs align poorly as maps, and for a nonlinear network weight averaging is not function averaging. A shared Gaussian-OT reference fixes common functional coordinates and reduces the first gap, while a linear residual closes the second exactly. Together, they turn weight averaging into function averaging, which yields merged models that improve on their members and enables one-round composition under structured heterogeneity. Because the head geometry is public, the same construction also determines when averaging helps and when a mixture is needed, without any data sharing. Beyond this model class, the same law and floor explain why fine-tunes of a shared 133M-parameter generator merge. Building canonical parameterizations into large backbones trained from scratch is left to future work. Our claims concern one-step generators trained with a marginal objective in fixed latent spaces. CLRG models merge by construction for parties that share a public specification, whereas arbitrary pretrained models do not.

\section*{Acknowledgements}
SK acknowledges the support received from the Ministry of Education (MoE) in the form of a Research Fellowship. SC acknowledges the financial support received from Anusandhan National Research Foundation (ANRF) via grant no. CRG/2023/007667.

\section*{Code Availability}
The code to reproduce all experiments is available at \url{https://github.com/csccm-iitd/CLRG}. 

\bibliographystyle{unsrtnat}
\bibliography{references}

@InProceedings{wortsman2022soups,
  title = 	 {Model soups: averaging weights of multiple fine-tuned models improves accuracy without increasing inference time},
  author =       {Wortsman, Mitchell and Ilharco, Gabriel and Gadre, Samir Ya and Roelofs, Rebecca and Gontijo-Lopes, Raphael and Morcos, Ari S and Namkoong, Hongseok and Farhadi, Ali and Carmon, Yair and Kornblith, Simon and Schmidt, Ludwig},
  booktitle = 	 {Proceedings of the 39th International Conference on Machine Learning (ICML)},
  pages = 	 {23965--23998},
  year = 	 {2022},
  volume = 	 {162},
  series = 	 {Proceedings of Machine Learning Research},
  publisher =    {PMLR},
}

@inproceedings{ainsworth2023git,
  title     = {{Git Re-Basin}: Merging Models modulo Permutation Symmetries},
  author    = {Ainsworth, Samuel K. and Hayase, Jonathan and Srinivasa, Siddhartha},
  booktitle = {The Eleventh International Conference on Learning Representations (ICLR)},
  year      = {2023}
}

@inproceedings{singh2020fusion,
  title     = {Model Fusion via Optimal Transport},
  author    = {Singh, Sidak Pal and Jaggi, Martin},
  booktitle = {Advances in Neural Information Processing Systems 33 (NeurIPS)},
  year      = {2020}
}

@inproceedings{entezari2022role,
  title     = {The Role of Permutation Invariance in Linear Mode Connectivity of Neural Networks},
  author    = {Entezari, Rahim and Sedghi, Hanie and Saukh, Olga and Neyshabur, Behnam},
  booktitle = {The Tenth International Conference on Learning Representations (ICLR)},
  year      = {2022}
}

@inproceedings{jordan2023repair,
  title     = {{REPAIR}: {RE}normalizing Permuted Activations for Interpolation Repair},
  author    = {Jordan, Keller and Sedghi, Hanie and Saukh, Olga and Entezari, Rahim and Neyshabur, Behnam},
  booktitle = {The Eleventh International Conference on Learning Representations (ICLR)},
  year      = {2023}
}

@inproceedings{ilharco2023editing,
  title     = {Editing Models with Task Arithmetic},
  author    = {Ilharco, Gabriel and Ribeiro, Marco Tulio and Wortsman, Mitchell and Gururangan, Suchin and Schmidt, Ludwig and Hajishirzi, Hannaneh and Farhadi, Ali},
  booktitle = {The Eleventh International Conference on Learning Representations (ICLR)},
  year      = {2023}
}

@inproceedings{matena2022merging,
  title = {Merging Models with {F}isher-Weighted Averaging},
  author = {Matena, Michael S. and Raffel, Colin},
  booktitle = {Advances in Neural Information Processing Systems 35 (NeurIPS)},
  pages = {17703--17716},
  year = {2022}
}

@inproceedings{yadav2023ties,
  title     = {{TIES-Merging}: Resolving Interference When Merging Models},
  author    = {Yadav, Prateek and Tam, Derek and Choshen, Leshem and Raffel, Colin and Bansal, Mohit},
  booktitle = {Advances in Neural Information Processing Systems 36 (NeurIPS)},
  year      = {2023}
}

@inproceedings{mcmahan2017communication,
  title = {Communication-Efficient Learning of Deep Networks from Decentralized Data},
  author = {McMahan, H. Brendan and Moore, Eider and Ramage, Daniel and Hampson, Seth and Ag{\"u}era y Arcas, Blaise},
  booktitle = {Proceedings of the 20th International Conference on Artificial Intelligence and Statistics (AISTATS)},
  series = {Proceedings of Machine Learning Research},
  volume = {54},
  pages = {1273--1282},
  year = {2017}
}

@article{kairouz2021advances,
  title   = {Advances and Open Problems in Federated Learning},
  author  = {Kairouz, Peter and McMahan, H. Brendan and others},
  journal = {Foundations and Trends in Machine Learning},
  volume  = {14},
  number  = {1--2},
  pages   = {1--210},
  year    = {2021}
}

@inproceedings{zhang2022dense,
  title     = {{DENSE}: Data-Free One-Shot Federated Learning},
  author    = {Zhang, Jie and Chen, Chen and Li, Bo and Lyu, Lingjuan and Wu, Shuang and Ding, Shouhong and Shen, Chunhua and Wu, Chao},
  booktitle = {Advances in Neural Information Processing Systems 35 (NeurIPS)},
  year      = {2022}
}

@article{guha2019one,
  title   = {One-Shot Federated Learning},
  author  = {Guha, Neel and Talwalkar, Ameet and Smith, Virginia},
  journal = {arXiv preprint arXiv:1902.11175},
  year    = {2019}
}

@inproceedings{lin2020ensemble,
  title     = {Ensemble Distillation for Robust Model Fusion in Federated Learning},
  author    = {Lin, Tao and Kong, Lingjing and Stich, Sebastian U. and Jaggi, Martin},
  booktitle = {Advances in Neural Information Processing Systems 33 (NeurIPS)},
  year      = {2020}
}

@article{rasouli2020fedgan,
  title   = {{FedGAN}: Federated Generative Adversarial Networks for Distributed Data},
  author  = {Rasouli, Mohammad and Sun, Tao and Rajagopal, Ram},
  journal = {arXiv preprint arXiv:2006.07228},
  year    = {2020}
}

@article{brenier1991polar,
  title   = {Polar Factorization and Monotone Rearrangement of Vector-Valued Functions},
  author  = {Brenier, Yann},
  journal = {Communications on Pure and Applied Mathematics},
  volume  = {44},
  number  = {4},
  pages   = {375--417},
  year    = {1991},
  publisher={Wiley Online Library}
}

@article{bhatia2019bures,
  title={On the {B}ures--{W}asserstein distance between positive definite matrices},
  author={Bhatia, Rajendra and Jain, Tanvi and Lim, Yongdo},
  journal={Expositiones Mathematicae},
  volume={37},
  number={2},
  pages={165--191},
  year={2019},
  publisher={Elsevier}
}

@inproceedings{heusel2017gans,
  title = {{GANs} Trained by a Two Time-Scale Update Rule Converge to a Local {N}ash Equilibrium},
  author = {Heusel, Martin and Ramsauer, Hubert and Unterthiner, Thomas and Nessler, Bernhard and Hochreiter, Sepp},
  booktitle = {Advances in Neural Information Processing Systems 30 (NeurIPS)},
  year = {2017}
}

@article{peyre2019computational,
  title   = {Computational Optimal Transport: With Applications to Data Science},
  author  = {Peyr{\'e}, Gabriel and Cuturi, Marco},
  journal = {Foundations and Trends in Machine Learning},
  volume  = {11},
  number  = {5--6},
  pages   = {355--607},
  year    = {2019}
}

@article{gretton2012kernel,
  title   = {A Kernel Two-Sample Test},
  author  = {Gretton, Arthur and Borgwardt, Karsten M. and Rasch, Malte J. and Sch{\"o}lkopf, Bernhard and Smola, Alexander},
  journal = {Journal of Machine Learning Research},
  volume  = {13},
  pages   = {723--773},
  year    = {2012}
}

@inproceedings{dziugaite2015training,
  title     = {Training Generative Neural Networks via Maximum Mean Discrepancy Optimization},
  author    = {Dziugaite, Gintare Karolina and Roy, Daniel M. and Ghahramani, Zoubin},
  booktitle = {Proceedings of the 31st Conference on Uncertainty in Artificial Intelligence (UAI)},
  year      = {2015}
}

@inproceedings{kynkaanniemi2019improved,
  title     = {Improved Precision and Recall Metric for Assessing Generative Models},
  author    = {Kynk{\"a}{\"a}nniemi, Tuomas and Karras, Tero and Laine, Samuli and Lehtinen, Jaakko and Aila, Timo},
  booktitle = {Advances in Neural Information Processing Systems 32 (NeurIPS)},
  year      = {2019}
}

@inproceedings{parmar2022aliased,
  title     = {On Aliased Resizing and Surprising Subtleties in {GAN} Evaluation},
  author    = {Parmar, Gaurav and Zhang, Richard and Zhu, Jun-Yan},
  booktitle = {Proceedings of the IEEE/CVF Conference on Computer Vision and Pattern Recognition (CVPR)},
  year      = {2022}
}

@inproceedings{rahimi2007random,
  title     = {Random Features for Large-Scale Kernel Machines},
  author    = {Rahimi, Ali and Recht, Benjamin},
  booktitle = {Advances in Neural Information Processing Systems 20 (NeurIPS)},
  year      = {2007}
}

@article{breiman1996bagging,
  title   = {Bagging Predictors},
  author  = {Breiman, Leo},
  journal = {Machine Learning},
  volume  = {24},
  number  = {2},
  pages   = {123--140},
  year    = {1996}
}

@article{dwork2014algorithmic,
  title   = {The Algorithmic Foundations of Differential Privacy},
  author  = {Dwork, Cynthia and Roth, Aaron},
  journal = {Foundations and Trends in Theoretical Computer Science},
  volume  = {9},
  number  = {3--4},
  pages   = {211--487},
  year    = {2014}
}

@inproceedings{kingma2014auto,
  title     = {Auto-Encoding Variational {Bayes}},
  author    = {Kingma, Diederik P. and Welling, Max},
  booktitle = {The Second International Conference on Learning Representations (ICLR)},
  year      = {2014}
}

@inproceedings{rombach2022high,
  title     = {High-Resolution Image Synthesis with Latent Diffusion Models},
  author    = {Rombach, Robin and Blattmann, Andreas and Lorenz, Dominik and Esser, Patrick and Ommer, Bj{\"o}rn},
  booktitle = {Proceedings of the IEEE/CVF Conference on Computer Vision and Pattern Recognition (CVPR)},
  year      = {2022}
}

@inproceedings{karras2019style,
  title     = {A Style-Based Generator Architecture for Generative Adversarial Networks},
  author    = {Karras, Tero and Laine, Samuli and Aila, Timo},
  booktitle = {Proceedings of the IEEE/CVF Conference on Computer Vision and Pattern Recognition (CVPR)},
  year      = {2019}
}

@techreport{krizhevsky2009learning,
  title       = {Learning Multiple Layers of Features from Tiny Images},
  author      = {Krizhevsky, Alex},
  institution = {University of Toronto},
  year        = {2009}
}

@inproceedings{deng2009imagenet,
  title     = {{ImageNet}: A Large-Scale Hierarchical Image Database},
  author    = {Deng, Jia and Dong, Wei and Socher, Richard and Li, Li-Jia and Li, Kai and Fei-Fei, Li},
  booktitle = {Proceedings of the IEEE Conference on Computer Vision and Pattern Recognition (CVPR)},
  pages = {248--255},
year      = {2009}
}

@article{lecun1998gradient,
  title   = {Gradient-Based Learning Applied to Document Recognition},
  author  = {LeCun, Yann and Bottou, L{\'e}on and Bengio, Yoshua and Haffner, Patrick},
  journal = {Proceedings of the IEEE},
  volume  = {86},
  number  = {11},
  pages   = {2278--2324},
  year    = {1998}
}

@inproceedings{liu2025one,
title = {One-shot Federated Learning Methods: A Practical Guide},
author = {Liu, Xiang and Tang, Zhenheng and Li, Xia and Song, Yijun and Ji, Sijie and Liu, Zemin and Han, Bo and Jiang, Linshan and Li, Jialin},
booktitle = {Proceedings of the Thirty-Fourth International Joint Conference on Artificial Intelligence (IJCAI)},
pages = {10573--10581},
year = {2025}
}

@article{huang2022cross,
  title={Cross-Silo Federated Learning: Challenges and Opportunities},
  author={Huang, Chao and Huang, Jianwei and Liu, Xin},
  journal={arXiv preprint arXiv:2206.12949},
  year={2022}
}

@inproceedings{avrahami2022gancocktail,
  title = {{GAN} Cocktail: Mixing {GAN}s without Dataset Access},
  author = {Avrahami, Omri and Lischinski, Dani and Fried, Ohad},
  booktitle = {Proceedings of the European Conference on Computer Vision (ECCV)},
  series = {Lecture Notes in Computer Science},
  volume = {13683},
  pages = {205--221},
  year = {2022}
}

@inproceedings{biggs2024diffusionsoup,
  title = {Diffusion Soup: Model Merging for Text-to-Image Diffusion Models},
  author = {Biggs, Benjamin and Seshadri, Arjun and Zou, Yang and Jain, Achin and Golatkar, Aditya and Xie, Yusheng and Achille, Alessandro and Swaminathan, Ashwin and Soatto, Stefano},
  booktitle = {Proceedings of the European Conference on Computer Vision (ECCV)},
  pages = {257--274},
year = {2024}
}

@inproceedings{shah2024ziplora,
  title = {{ZipLoRA}: Any Subject in Any Style by Effectively Merging {LoRA}s},
  author = {Shah, Viraj and Ruiz, Nataniel and Cole, Forrester and Lu, Erika and Lazebnik, Svetlana and Li, Yuanzhen and Jampani, Varun},
  booktitle = {Proceedings of the European Conference on Computer Vision (ECCV)},
  year = {2024}
}

@inproceedings{chen2025iteris,
  title = {{IterIS}: Iterative Inference-Solving Alignment for {LoRA} Merging},
  author = {Chen, Hongxu and Wang, Zhen and Li, Runshi and Zhu, Bowei and Chen, Long},
  booktitle = {Proceedings of the IEEE/CVF Conference on Computer Vision and Pattern Recognition (CVPR)},
  pages = {4829--4838},
  year = {2025}
}

@inproceedings{wei2026ssrmerge,
  title = {{SSR-Merge}: Subspace Signal Routing for Training-Free {LoRA} Merging in Diffusion Models},
  author = {Wei, Zhengxuan and Dong, Yi and Li, Zonghui and Lin, Xianhui and Liu, Xing and Gu, Hong and Zhang, Shaofeng and Li, Wenbin and Fan, Qi},
  booktitle = {Proceedings of the 43rd International Conference on Machine Learning (ICML)},
  series = {Proceedings of Machine Learning Research},
  volume = {306},
pages = {133561--133580},
  year = {2026}
}

@inproceedings{hu2025fissionvae,
  title = {{FissionVAE}: Federated Non-{IID} Image Generation with Latent Space and Decoder Decomposition},
  author = {Hu, Chen and Ren, Hanchi and Deng, Jingjing and Xie, Xianghua and Ma, Xiaoke},
  booktitle = {Proceedings of the Thirty-Fourth International Joint Conference on Artificial Intelligence (IJCAI)},
  pages = {5363--5371},
  year = {2025}
}

@inproceedings{deng2026drifting,
  title = {Generative Modeling via Drifting},
  author = {Deng, Mingyang and Li, He and Li, Tianhong and Du, Yilun and He, Kaiming},
  booktitle = {Advances in Neural Information Processing Systems 39 (NeurIPS)},
  year = {2026}
}

@inproceedings{choi2020starganv2,
  title = {{StarGAN} v2: Diverse Image Synthesis for Multiple Domains},
  author = {Choi, Yunjey and Uh, Youngjung and Yoo, Jaejun and Ha, Jung-Woo},
  booktitle = {Proceedings of the IEEE/CVF Conference on Computer Vision and Pattern Recognition (CVPR)},
  year = {2020}
}

@inproceedings{karras2020ada,
  title = {Training Generative Adversarial Networks with Limited Data},
  author = {Karras, Tero and Aittala, Miika and Hellsten, Janne and Laine, Samuli and Lehtinen, Jaakko and Aila, Timo},
  booktitle = {Advances in Neural Information Processing Systems 33 (NeurIPS)},
  year = {2020}
}

@inproceedings{ortizjimenez2023tangent,
  title = {Task Arithmetic in the Tangent Space: Improved Editing of Pre-Trained Models},
  author = {Ortiz-Jim{\'e}nez, Guillermo and Favero, Alessandro and Frossard, Pascal},
  booktitle = {Advances in Neural Information Processing Systems 36 (NeurIPS)},
  year = {2023}
}

@book{kuczma2009functional,
  title = {An Introduction to the Theory of Functional Equations and Inequalities: {C}auchy's Equation and {J}ensen's Inequality},
  author = {Kuczma, Marek},
  note = {Edited by Attila Gil{\'a}nyi},
  edition = {2nd},
  publisher = {Birkh{\"a}user},
  address = {Basel},
  year = {2009}
}

@inproceedings{shokri2017membership,
  title = {Membership Inference Attacks Against Machine Learning Models},
  author = {Shokri, Reza and Stronati, Marco and Song, Congzheng and Shmatikov, Vitaly},
  booktitle = {IEEE Symposium on Security and Privacy (SP)},
  pages = {3--18},
  year = {2017}
}

@inproceedings{binkowski2018kid,
  title = {Demystifying {MMD} {GAN}s},
  author = {Bi{\'n}kowski, Miko{\l}aj and Sutherland, Danica J. and Arbel, Michael and Gretton, Arthur},
  booktitle = {International Conference on Learning Representations (ICLR)},
  year = {2018}
}

@article{park2026priming,
  title = {Are We Overthinking One-Step Generation?},
  author = {Park, Woobin and Kim, Jaeyeon and Du, Yilun and Chen, Sitan and Han, Bohyung},
  journal = {arXiv preprint arXiv:2610.20331},
  year = {2026}
}

\clearpage
\appendix
\renewcommand{\proofin}[1]{}  % restated results in the appendix carry no self-pointer
\crefalias{section}{appendix}       % cleveref: name appendix sections "Appendix X"
\crefalias{subsection}{appendix}

% appendix numbering: sections A, B, ...; tables, figures, equations and algorithms A1, A2, ...
\setcounter{table}{0}
\setcounter{figure}{0}
\setcounter{equation}{0}
\setcounter{algorithm}{0}
\renewcommand{\thetable}{A\arabic{table}}
\renewcommand{\thefigure}{A\arabic{figure}}
\renewcommand{\theequation}{A\arabic{equation}}
\renewcommand{\thealgorithm}{A\arabic{algorithm}}
% unique hyperref anchors for the restarted appendix counters
\renewcommand{\theHtable}{A\arabic{table}}
\renewcommand{\theHfigure}{A\arabic{figure}}
\renewcommand{\theHequation}{A\arabic{equation}}
\renewcommand{\theHalgorithm}{A\arabic{algorithm}}

% float placement: pack the many appendix tables
\renewcommand{\topfraction}{0.95}
\renewcommand{\bottomfraction}{0.95}
\renewcommand{\textfraction}{0.05}
\renewcommand{\floatpagefraction}{0.85}
\setcounter{topnumber}{4}
\setcounter{bottomnumber}{4}
\setcounter{totalnumber}{8}

\etocdepthtag.toc{appendix}
\etocsettagdepth{mainbody}{none}
\etocsettagdepth{appendix}{subsection}
\renewcommand{\contentsname}{Appendix Contents}
\tableofcontents

\clearpage

\section{Proof of Theorem 1 (Collapse)}
\label{app:collapse}

\begin{tcolorbox}[resultbox]
\thmcollapse*
\end{tcolorbox}
\begin{proof}
Throughout, $\gamma=\N(0,I_d)$ and $\nu$ is non-degenerate, centrally symmetric about $0$, with Brenier map $T=\nabla\psi$ satisfying $T_\#\gamma=\nu$. We show in turn that $T$ is odd, that both generators are optimal, and that their convex averages rescale $\nu$ and collapse at the midpoint.

\emph{Step 1: $T$ is odd.}  Define $S(\varepsilon):=-T(-\varepsilon)$. Since $\gamma$ and $\nu$ are both symmetric, $(-\mathrm{id})_\#\gamma=\gamma$ and $(-\mathrm{id})_\#\nu=\nu$, so
\[
S_\#\gamma=(-\mathrm{id})_\#\,T_\#\,(-\mathrm{id})_\#\,\gamma=(-\mathrm{id})_\#\,\nu=\nu .
\]
Moreover $S=\nabla\tilde\psi$ for the convex potential $\tilde\psi(x):=\psi(-x)$, so $S$ is also a Brenier map from $\gamma$ to $\nu$. Uniqueness of the Brenier map then forces $S=T$ $\gamma$-a.e., that is,
\[
-T(-\varepsilon)=T(\varepsilon),
\]
so $T$ is odd.

\emph{Step 2: both generators are optimal.}  $G_1=T$ pushes $\gamma$ to $\nu$ by definition, and $G_2=T\circ(-\mathrm{id})$ pushes $\gamma$ to $\nu$ by Step 1. Any marginal discrepancy whose minimum is attained exactly when the generated law equals $\nu$ is therefore minimized by both $G_1$ and $G_2$.

\emph{Step 3: convex averages rescale the target.}  By oddness, $G_2(\varepsilon)=T(-\varepsilon)=-T(\varepsilon)=-G_1(\varepsilon)$, so for $\alpha\in[0,1]$,
\[
G_\alpha(\varepsilon)=\alpha\,T(\varepsilon)+(1-\alpha)\big(-T(\varepsilon)\big)=(2\alpha-1)\,T(\varepsilon).
\]
Pushing forward, $G_{\alpha\#}\gamma$ is the law of $(2\alpha-1)X$ with $X\sim\nu$, i.e.\ the $(2\alpha-1)$-scaling of $\nu$. At $\alpha=\tfrac12$ the scale factor vanishes, so $G_{1/2}\equiv0$ and $G_{1/2\#}\gamma=\delta_0$. The midpoint thus loses $W_1(\delta_0,\nu)=\E_{X\sim\nu}\|X\|>0$, and every $\alpha\neq0,1$ yields a strictly rescaled, hence strictly suboptimal, marginal.
\end{proof}

\begin{figure}[!htbp]
\centering
\includegraphics[width=\textwidth]{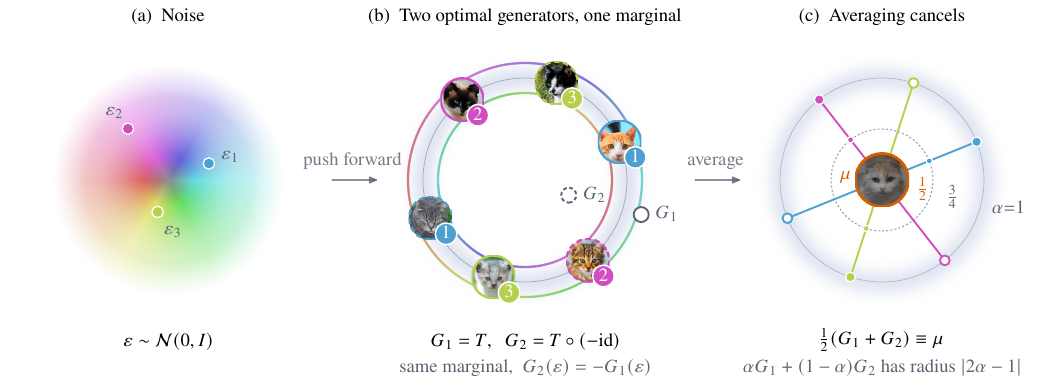}
\caption{The construction of \cref{thm:collapse} in two dimensions. (a) Gaussian noise, colored by angle. (b) The radial Brenier map $G_1=T$ and its gauge twin $G_2=T\circ(-\mathrm{id})$ produce the same ring but send each $\varepsilon_i$ to opposite sides. (c) Their average is the mean $\mu$ of the target; in general $\alpha G_1+(1-\alpha)G_2$ lies on the ring of radius $|2\alpha-1|$. Thumbnails are real samples (\cref{fig:hero}).}
\label{fig:thm0}
\end{figure}

\paragraph{A concrete instance.}
Take $\nu=\tfrac12\delta_{-1}+\tfrac12\delta_{+1}$ on $\R$ with $G_1=\operatorname{sign}$ and $G_2=-\operatorname{sign}$. The two optima are anti-coupled: their squared map distance is $D^2=4$, twice the independent-coupling value $D^2=2$, and the midpoint places all mass at $0$, outside the support of $\nu$. \Cref{fig:thm0} illustrates the exact construction in two dimensions.

\section{Reference-Proximity Bound (Safety)}
\label{app:safety}

\Cref{sec:canonical-generators} states the reference-proximity property informally; here we give the formal statement and its proof. The bound shows that an averaged residual model cannot drift arbitrarily far from the shared reference, regardless of permutation alignment.

\begin{apptheorem}[Reference-proximity bound]
Let $G_{\theta_i}(x)=R(x)+N_{\theta_i}(x)$ share the reference $R$.
\emph{(a) Frozen features (CLRG).} If $N_{\theta_i}(x)=W^{(i)}\phi(x)$ with a fixed shared feature map $\phi$ and $\|W^{(i)}\|\le r$ for all $i$, then the average $\bar\theta=\frac1k\sum_i\theta_i$ satisfies
\[
\E_{x\sim\gamma}\big\|G_{\bar\theta}(x)-R(x)\big\|^2\le r^2B^2,\quad B^2:=\E_{x\sim\gamma}\|\phi(x)\|^2 .
\]
\emph{(b) General residual networks.} If $N_{\theta_i}(x)=W^{(i)}\phi_{h_i}(x)$ with trainable hidden parameters $h_i$ and $\sup_{h\in\mathrm{conv}\{h_i\}}\E_{x\sim\gamma}\|\phi_h(x)\|^2\le B^2$, the same bound holds with $\phi_{\bar h}$.
In either case, if $\mathcal L$ is $\Lambda$-Lipschitz in the generator map (in $L^2(\gamma)$) near $R$, then $\mathcal L(\bar\theta)\le\mathcal L(R)+\Lambda r B$.
\end{apptheorem}

\begin{proof}
\emph{Part (a).} Because $\phi$ is shared and fixed, the average is $G_{\bar\theta}(x)=R(x)+W^{\mathrm{avg}}\phi(x)$ with $W^{\mathrm{avg}}=\frac1k\sum_iW^{(i)}$. Convexity of the operator norm gives
\[
\|W^{\mathrm{avg}}\|=\Big\|\tfrac1k\textstyle\sum_iW^{(i)}\Big\|\le\tfrac1k\sum_i\|W^{(i)}\|\le r ,
\]
and therefore
\begin{align*}
\E_{x\sim\gamma}\|G_{\bar\theta}(x)-R(x)\|^2
&=\E_{x\sim\gamma}\|W^{\mathrm{avg}}\phi(x)\|^2\\
&\le\|W^{\mathrm{avg}}\|^2\,\E_{x\sim\gamma}\|\phi(x)\|^2\\
&\le r^2B^2 .
\end{align*}

\emph{Part (b).} The averaged hidden parameter is $\bar h=\frac1k\sum_ih_i\in\mathrm{conv}\{h_i\}$, so $\E_{x\sim\gamma}\|\phi_{\bar h}(x)\|^2\le B^2$ by hypothesis, and the estimate of Part (a) applies verbatim with $\phi_{\bar h}$ in place of $\phi$.

\emph{Loss bound.} By Lipschitzness of $\mathcal L$ near $R$, $\mathcal L(\bar\theta)-\mathcal L(R)\le\Lambda\,\|G_{\bar\theta}-R\|_{L^2(\gamma)}\le\Lambda r B$. We use the expectation rather than a pointwise bound because $\gamma$ has unbounded support; $\Lambda<\infty$ holds for bounded-kernel MMD.
\end{proof}

\paragraph{Empirical check.} Along the hidden-weight interpolation path between two trained models, $\E\|\phi_h\|^2$ stays below its endpoint value $B^2=4.0$ and drops by about $40\times$ at the midpoint. This collapse of the features at the midpoint is precisely why trained-hidden models degrade toward the reference under merging.

\section{Proofs of Theorem 2 (Variance Identity), Corollary 1 and Proposition 1}
\label{app:law}

\begin{figure}[!htbp]
\centering
\includegraphics[width=\textwidth]{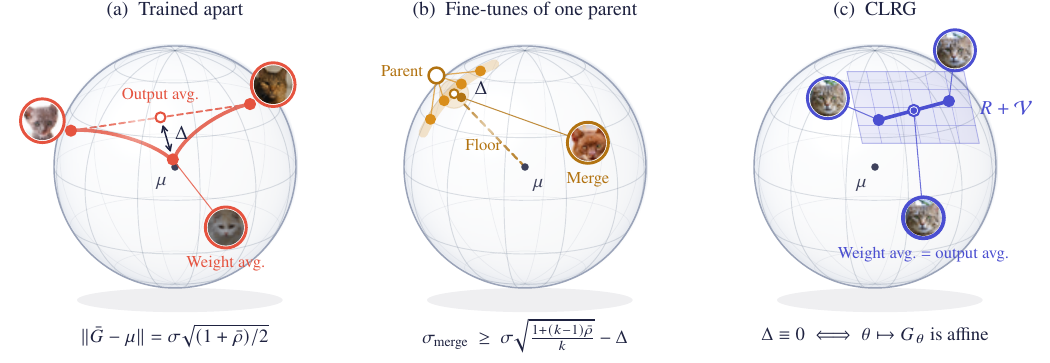}
\caption{Geometry of merging in $\mathcal H=L^2(\gamma;\R^d)$; generators with mean $\mu$ and variance $\sigma^2$ lie on a sphere of radius $\sigma$. \textbf{(a)}~Independent runs are nearly orthogonal, so their function average falls inside the sphere (\cref{thm:law}), and the weight average deviates further by $\Delta_{\mathrm{param}}$. \textbf{(b)}~Fine-tunes of one parent are highly correlated with small $\Delta_{\mathrm{param}}$, which gives the floor of \cref{cor:floor}. \textbf{(c)}~CLRG models lie in the affine family $R+\mathcal V$, so $\Delta_{\mathrm{param}}=0$ (\cref{thm:exact}). Images are illustrative.}
\label{fig:geometry}
\end{figure}

\begin{tcolorbox}[resultbox]
\thmlaw*
\end{tcolorbox}
\cref{fig:geometry} illustrates the identity geometrically: in $\mathcal H$, centered generators are vectors of norm $\sigma$, and $\bar\rho$ is the mean cosine between them.

\begin{proof}
Fix a class and let $\bar G_{\mathrm{fun}}:=\frac1k\sum_iG_i$ denote the function average. Write $\tilde G_i(\varepsilon):=G_i(\varepsilon)-\mu$ for the centered maps at shared noise $\varepsilon$, so that $\bar G_{\mathrm{fun}}(\varepsilon)-\mu=\frac1k\sum_i\tilde G_i(\varepsilon)$. By hypothesis $\E\tilde G_i=0$ and $\E\|\tilde G_i\|^2=\sigma^2$ for every $i$, and the pairwise map correlation is $\rho_{ij}=\E\langle\tilde G_i,\tilde G_j\rangle/\sigma^2$, so that $\E\langle\tilde G_i,\tilde G_j\rangle=\sigma^2\rho_{ij}$ with $\rho_{ii}=1$.

\emph{Step 1: variance of the function average.} Expanding the squared norm of the centered average,
\[
\E\Big\|\tfrac1k\sum_i\tilde G_i\Big\|^2
=\frac1{k^2}\sum_{i,j}\E\langle\tilde G_i,\tilde G_j\rangle
=\frac{\sigma^2}{k^2}\sum_{i,j}\rho_{ij}.
\]
Split the double sum into its $k$ diagonal terms, each equal to $1$, and its $k(k-1)$ off-diagonal terms, whose mean is $\bar\rho$:
\[
\sum_{i,j}\rho_{ij}=k+k(k-1)\bar\rho .
\]
Substituting and dividing by $\sigma^2$ gives the identity
\[
\frac{\E\|\bar G_{\mathrm{fun}}(\varepsilon)-\mu\|^2}{\sigma^2}=\frac{1+(k-1)\bar\rho}{k}.
\]
\emph{Step 2: relation to the map distance.} By polarization, the centered maps satisfy $\E\|\tilde G_i-\tilde G_j\|^2=\E\|\tilde G_i\|^2+\E\|\tilde G_j\|^2-2\E\langle\tilde G_i,\tilde G_j\rangle=2\sigma^2(1-\rho_{ij})$. Dividing by the data variance $\sigma_c^2$ that normalizes \cref{eq:map-distance} gives $D_{ij}^2=2(\sigma^2/\sigma_c^2)(1-\rho_{ij})$; solving for $\rho_{ij}$ and averaging over pairs gives $\bar\rho=1-(\sigma_c^2/\sigma^2)\,\bar D^2/2$. Beyond the stated equal-mean and equal-variance conditions, no distributional, architectural, or training assumption enters. For CLRG the identity transfers to weight averaging verbatim, since there weight averaging is function averaging (\cref{thm:exact}).
\end{proof}

\paragraph{Numerical check.} For centered member outputs with a common mean, the expression $1-(\sigma_c^2/\sigma^2)\bar D^2/2$ matches the inner-product $\bar\rho$ to $10^{-4}$ on both CIFAR and FFHQ; with uncentered outputs the discrepancy is $0.032$ on FFHQ, so the centering is necessary.

\begin{tcolorbox}[resultbox]
\corfloor*
\end{tcolorbox}

\begin{proof}
In $L^2(\gamma)$, the triangle inequality gives $\|G_{\bar\theta}-\mu\|\ge\|\bar G_{\mathrm{fun}}-\mu\|-\|G_{\bar\theta}-\bar G_{\mathrm{fun}}\|$. The first term on the right is $\sigma\sqrt{(1+(k-1)\bar\rho)/k}$ by \cref{thm:law}, and the second is $\Delta_{\mathrm{param}}$ by definition. For CLRG, \cref{thm:exact}(a) gives $G_{\bar\theta}=\bar G_{\mathrm{fun}}$ pointwise, so $\Delta_{\mathrm{param}}=0$ and the two sides are equal.
\end{proof}

\begin{figure}[!htbp]
\centering
\includegraphics[width=\textwidth]{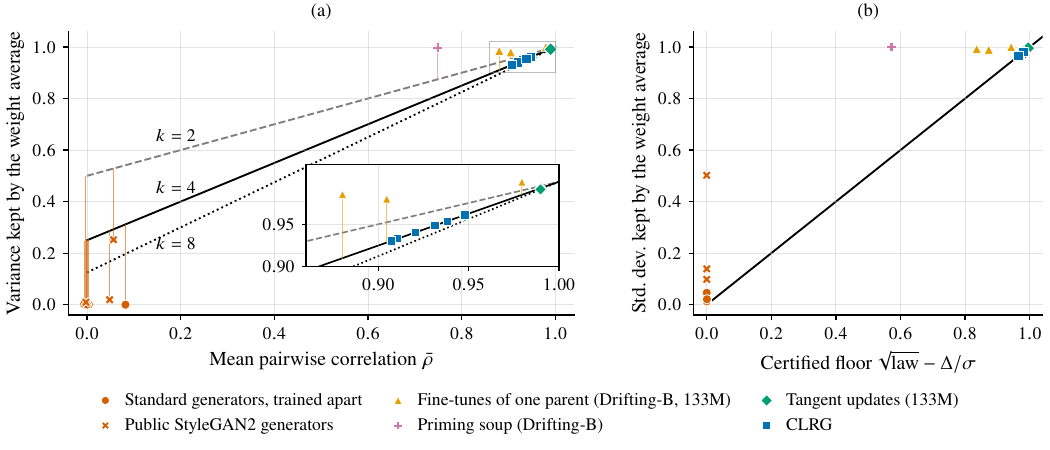}
\caption{The collapse--bagging law across scales. (a) Variance kept by the weight average against $\bar\rho$, with the law $(1+(k-1)\bar\rho)/k$ for $k=2,4,8$. Runs: Standard and public StyleGAN2 generators, Drifting-B fine-tunes and tangent updates, the Priming B-160 soup \citep{park2026priming}, and CLRG. (b) Kept standard deviation against the floor of \cref{cor:floor} (negative floors drawn at 0); every run lies on or above the diagonal up to $6\times10^{-4}$.}
\label{fig:lawscales}
\end{figure}

Panel (b) of \cref{fig:geometry} draws this floor, and \cref{fig:lawscales} places every experiment of the paper against it.

\begin{tcolorbox}[resultbox]
\propgap*
\end{tcolorbox}

\begin{proof}
Let $h_i=\theta_i-\bar\theta$, so that $\sum_i h_i=0$.

\emph{Step 1: expansion of each member.} By the integral form of Taylor's theorem along the segment from $\bar\theta$ to $\theta_i$, which lies in $\mathrm{conv}\{\theta_1,\dots,\theta_k\}$,
\[
G_{\theta_i}=G_{\bar\theta}+J_{\bar\theta}h_i+r_i,\qquad r_i=\int_0^1\big[J_{\bar\theta+th_i}-J_{\bar\theta}\big]h_i\,dt .
\]
Since $J$ is $M$-Lipschitz, the remainder satisfies
\[
\|r_i\|\le\int_0^1 Mt\,\|h_i\|^2\,dt=\tfrac M2\|h_i\|^2 .
\]

\emph{Step 2: averaging.} Averaging over $i$, the first-order terms cancel because $\sum_i h_i=0$ and $J_{\bar\theta}$ is linear, so $\bar G_{\mathrm{fun}}-G_{\bar\theta}=\frac1k\sum_i r_i$. The triangle inequality then gives
\[
\Delta_{\mathrm{param}}\le\frac1k\sum_i\|r_i\|\le\frac M2\cdot\frac1k\sum_i\|h_i\|^2 .
\]
\end{proof}

\needspace{16\baselineskip}
\section{Proof of Theorem 3 (Exact Merging and Necessity)}
\label{app:exact}

\begin{tcolorbox}[resultbox]
\thmexact*
\end{tcolorbox}
\begin{proof}
\emph{Part (a): sufficiency.} The CLRG map $G_W(\varepsilon,c)=R(\varepsilon,c)+W_c\,\phi(\varepsilon,c)$ is affine in the head $W$: the reference $R$ and the features $\phi$ are shared and fixed, and enter without any dependence on $W$. Hence for weights $\alpha_i\ge0$ with $\sum_i\alpha_i=1$, linearity of the head term gives, pointwise in $(\varepsilon,c)$,
\begin{align*}
\sum_i\alpha_i\,G_{W^{(i)}}(\varepsilon,c)
&= R(\varepsilon,c)+\Big(\sum_i\alpha_iW_c^{(i)}\Big)\phi(\varepsilon,c)\\
&= G_{\sum_i\alpha_iW^{(i)}}(\varepsilon,c).
\end{align*}
Averaging heads therefore equals averaging generator functions exactly, at every width and dimension. The trainable parameter carries no permutation symmetry, so the gauge orbit of \cref{thm:collapse} is absent by construction; numerically, the identity holds to within $10^{-6}$.

\emph{Part (b): necessity.} \emph{Case $\alpha=\tfrac12$.} Let $\theta\mapsto G_\theta$ be continuous into $L^2(\gamma)$ and set $A(\theta):=G_\theta-G_0$, so $A(0)=0$. The hypothesis says $A\big(\tfrac{\theta+\theta'}2\big)=\tfrac12\big(A(\theta)+A(\theta')\big)$ for all $\theta,\theta'$ (Jensen's equation).
\begin{enumerate}
\item With $\theta'=0$: $A(\theta/2)=\tfrac12A(\theta)$.
\item Hence $\tfrac12A(\theta+\theta')=A\big(\tfrac{\theta+\theta'}2\big)=\tfrac12\big(A(\theta)+A(\theta')\big)$, i.e.\ $A$ is additive: $A(\theta+\theta')=A(\theta)+A(\theta')$.
\item Additivity gives $A(q\theta)=qA(\theta)$ for every rational $q$, and continuity extends this to real $q$, so $A$ is linear.
\item Hence $G_\theta=G_0+A(\theta)$ is affine. In the residual family $G_\theta=R+N_\theta$ with $N_0=0$, we get $G_0=R$ and $N_\theta=A(\theta)$ linear.
\end{enumerate}
\emph{General fixed $\alpha\in(0,1)$.} A continuous map satisfying $f(\alpha x+(1-\alpha)y)=\alpha f(x)+(1-\alpha)f(y)$ for one fixed $\alpha\in(0,1)$ satisfies Jensen's equation by the Dar\'oczy--P\'ales theorem \citep{kuczma2009functional}, and the case $\alpha=\tfrac12$ then applies.

A trained hidden layer makes $N_\theta$ nonlinear in $\theta$ and hence violates the identity, so the parameterization must be affine in the averaged parameters for weight averaging to equal function averaging, even for a single fixed averaging weight; CLRG (frozen features, linear head) is one such construction.
\end{proof}

\section{Proof of Proposition 2 (Variance Reduction)}
\label{app:bagging}

\begin{tcolorbox}[resultbox]
\propbagging*
\end{tcolorbox}

\begin{proof}
Write the average of the client estimators as $\bar W=W^\star+\bar\xi$, where $\bar\xi=\frac1k\sum_{i=1}^k\xi_i$ has mean zero.

\emph{Step 1: second-order expansion.} Since $W^\star$ is a local minimizer, $\nabla L(W^\star)=0$, and Taylor's theorem with Lagrange remainder gives
\[
L(\bar W)-L(W^\star)=\tfrac12\,\operatorname{vec}(\bar\xi)^{\top}H\,\operatorname{vec}(\bar\xi)+R_3,\qquad |R_3|\le\tfrac16\sup\|\nabla^3 L\|\,\|\bar\xi\|^3 .
\]

\emph{Step 2: expectation of the quadratic term.} Because $\bar\xi$ has mean zero, the expected quadratic form equals a trace against its covariance,
\[
\E\big[\tfrac12\,\operatorname{vec}(\bar\xi)^{\top}H\,\operatorname{vec}(\bar\xi)\big]=\tfrac12\tr\!\big(H\,\operatorname{Cov}(\operatorname{vec}\bar\xi)\big).
\]

\emph{Step 3: covariance of the average.} Expanding $\operatorname{Cov}(\operatorname{vec}\bar\xi)=\frac1{k^2}\sum_{i,j}\E\big[\operatorname{vec}\xi_i\,\operatorname{vec}\xi_j^{\top}\big]$ and separating the $k$ diagonal terms from the $k(k-1)$ off-diagonal ones, the definition of $C_\xi$ gives
\[
\operatorname{Cov}(\operatorname{vec}\bar\xi)=\frac1{k^2}\Big(k\,\Sigma_\xi+k(k-1)\,C_\xi\Big)=\frac1k\,\Sigma_\xi+\Big(1-\frac1k\Big)C_\xi .
\]

Taking expectations in the expansion and substituting the last two displays yields the stated identity, with the remainder bounded in expectation as stated. For a single model ($k=1$) the excess objective is $\tfrac12\tr(H\Sigma_\xi)$. If the client errors are uncorrelated ($C_\xi=0$), it decreases at rate $1/k$; otherwise the term $\tfrac12(1-\tfrac1k)\tr(HC_\xi)$ persists as $k\to\infty$.
\end{proof}

\section{Proofs of Proposition 3 (Mixture) and Lemma 1 (Head Distance)}
\label{app:operator}

\begin{tcolorbox}[resultbox]
\propmixture*
\end{tcolorbox}
\begin{proof}
Client $i$ holds $n_i$ samples from a distribution $p_i$ and trains a generator $G_i$ with marginal $\hat p_i:=(G_i)_\#\gamma$; write $n:=\sum_i n_i$ for the total sample count. The count-weighted mixture draws a client index $I$ with $\Pr[I=i]=n_i/n$ and then $x\sim(G_I)_\#\gamma$. For any measurable set $A$, the law of total probability gives
\begin{align*}
\Pr[x\in A]
&=\sum_i\Pr[I=i]\,\Pr[x\in A\mid I=i]\\
&=\sum_i\frac{n_i}{n}\,\hat p_i(A).
\end{align*}
Hence the mixture marginal is exactly $\sum_i(n_i/n)\hat p_i$, a plug-in estimate of the pooled distribution $\sum_i(n_i/n)p_i$ that requires a single round of communication.
\end{proof}

\begin{tcolorbox}[resultbox]
\lemkmetric*
\end{tcolorbox}
\begin{proof}
Because the reference and features are shared and frozen, two generators differ only through their heads. Writing $\Delta W_c:=W_c^{(i)}-W_c^{(j)}$,
\[
G_{W^{(i)}}(\varepsilon,c)-G_{W^{(j)}}(\varepsilon,c)
=\Delta W_c\,\phi(\varepsilon,c).
\]
Taking the $L^2(\varepsilon)$ norm and using $\|\Delta W_c\phi\|^2=\tr(\Delta W_c\,\phi\phi^{\!\top}\,\Delta W_c^{\!\top})$ followed by linearity of expectation,
\begin{align*}
\big\|G_{W^{(i)}}(\cdot,c)-G_{W^{(j)}}(\cdot,c)\big\|_{L^2(\varepsilon)}^2
&=\tr\!\big[\Delta W_c\,\E_\varepsilon[\phi\phi^{\!\top}]\,\Delta W_c^{\!\top}\big]\\
&=\tr\!\big[\Delta W_c\,K_c\,\Delta W_c^{\!\top}\big].
\end{align*}
The Gram matrix $K_c=\E_\varepsilon[\phi(\varepsilon,c)\phi(\varepsilon,c)^{\!\top}]$ depends only on the public feature seed, so both sides are computable from the transmitted heads alone, with no data exchange. Numerically, the identity holds to a relative error of $1.4\times10^{-8}$. 
\end{proof}

\paragraph{Aggregation procedure.}
\Cref{thm:kmetric} turns the head geometry into a decision rule. \cref{alg:clrg} states the full one-round protocol: clients train and transmit heads, the server measures pairwise function distances in the public $K$-metric, and compatible heads are averaged while incompatible ones are retained as a mixture. The largest-gap cut is data-free, and the whole procedure uses a single communication round.

\begin{algorithm}[t]
\caption{One-round compatibility-aware CLRG aggregation}
\label{alg:clrg}
\begin{algorithmic}[1]
\REQUIRE Public statistics $\{(\mu_c,\Sigma_c)\}_{c=1}^C$ and feature seed $s$; client $i\in\{1,\dots,k\}$ holds local data that is never shared
\STATE All clients instantiate the same reference $R$ and frozen features $\phi$ from the public seed $s$
\STATE Client $i$ trains its available heads $\{W_c^{(i)}:n_{i,c}>0\}$ and sends them with the counts $n_{i,c}$
\STATE Server computes the public Gram matrices $K_c=\E_\varepsilon[\phi(\varepsilon,c)\phi(\varepsilon,c)^{\!\top}]$
\STATE Server computes $d_K^2(W^{(i)},W^{(j)};c)=\tr[\Delta W_c\,K_c\,\Delta W_c^{\!\top}]$ with $\Delta W_c=W_c^{(i)}-W_c^{(j)}$ (\cref{thm:kmetric})
\STATE Server clusters compatible heads per class by a largest-gap cut
\STATE Server averages the heads within each cluster with weights $n_{i,c}$ and combines the clusters as a count-weighted mixture (\cref{thm:mixture})
\RETURN One averaged CLRG if a single cluster remains, otherwise the mixture of cluster-level CLRGs
\end{algorithmic}
\end{algorithm}

\section{Experimental Details}
\label{app:details}

All arms share one training and evaluation pipeline and differ only in the flags noted below; the released code reproduces every number. We summarize the architecture, optimization, data, and metrics here.

\subsection{Model Architectures}

Every generator maps noise $\varepsilon\sim\N(0,I_m)$ and a class index $c$ to a latent in $\R^d$. The four parameterizations compared throughout differ only in how the trainable part enters.

\begin{itemize}
\item \textbf{CLRG (ours).} $G_W(\varepsilon,c)=R(\varepsilon,c)+W_c\,\phi(\varepsilon,c)$, with noise dimension equal to the latent dimension $d$, the Bures reference $R(\varepsilon,c)=\mu_c+(\Sigma_c+\lambda I)^{1/2}\varepsilon$, and a frozen feature map $\phi$: a two-layer ReLU MLP on $[\varepsilon,\,e_c]$ with a frozen class embedding $e_c\in\R^{32}$, width $p=2048$ ($512$/$8192$ in the sweep), drawn once from a public seed and stored as buffers (identical across all clients and seeds). The only trainable tensor is the per-class head $W\in\R^{C\times d\times p}$, zero-initialized, and it is the only tensor communicated when merging.
\item \textbf{Trained-hidden Bures (control).} The same Bures reference plus a trainable two-layer residual (nonlinear in its parameters), zero-initialized at the output.
\item \textbf{Standard generator.} A plain class-conditional MLP with no reference, the from-scratch baseline.
\item \textbf{Diagonal-reference ablation.} CLRG with the reference replaced by the diagonal-affine map $R(\varepsilon,c)=\mu_c+\operatorname{diag}(\Sigma_c)^{1/2}\varepsilon$.
\end{itemize}

The residual networks (Standard generator and trained-hidden control) use hidden width $256$ and $3$ layers. The reference moments $(\mu_c,\Sigma_c)$ are the per-class sample mean and covariance from the training split; $\Sigma_c^{1/2}$ is formed by symmetric eigendecomposition with eigenvalues clamped at $0$, and $\lambda=10^{-4}$ ($10^{-3}$ after DP noise) regularizes it. The reference is deterministic given the data, with no training and no seed; $W=0$ recovers it exactly (the ``free reference'' null).

\subsection{Training and Hyperparameters}

All arms minimize the same class-wise multi-bandwidth squared Maximum Mean Discrepancy (MMD) between generated and real latents,
\begin{equation}
\widehat{\mathcal D}(P,Q)=\frac1{n^2}\sum_{i,i'}\kappa(x_i,x_{i'})+\frac1{m^2}\sum_{j,j'}\kappa(y_j,y_{j'})-\frac2{nm}\sum_{i,j}\kappa(x_i,y_j),
\label{eq:mmd}
\end{equation}
with $\kappa$ a sum of Gaussian kernels over the bandwidths $\{0.1,0.25,0.5,1,2\}\times\tilde m$, where $\tilde m$ is the median pairwise distance over $2000$ subsampled training latents (one global $\tilde m$, not per class). Optimization is identical for every arm and dataset, so all comparisons are budget-matched (\cref{tab:hparams}).

\begin{table}[!htbp]
\caption{Training hyperparameters, shared across arms unless stated. Seeds vary initialization and data order within an arm; the feature seed is public and shared.}
\label{tab:hparams}
\centering
\small
\setlength{\tabcolsep}{4pt}
\begin{tabular}{ll}
\toprule
Setting & Value \\
\midrule
Objective & squared MMD (\cref{eq:mmd}) \\
Optimizer & AdamW ($\beta{=}0.9,0.95$; wd $0$) \\
Learning rate & $10^{-3}$ ($300$-step warmup) \\
Grad clip / precision & global norm $5.0$ / fp32 \\
Training steps & $4000$ \\
Batch (per class) & $256$ noise $+$ $256$ real \\
Residual hidden / depth & $256$ / $3$ \\
Feature width $D$ & $2048$ ($512$/$8192$ sweep) \\
Models per arm $N$ & $8$--$16$ ($5$ FFHQ) \\
\bottomrule
\end{tabular}
\end{table}

\subsection{Datasets and Encoders}

Generation is performed in the latent space of a per-dataset autoencoder, then decoded for pixel metrics. We use CIFAR-10 (latent $d\in\{64,128\}$, $C{=}10$), MNIST ($d{=}6$, $C{=}10$), FFHQ ($d{=}256$, unconditional), and ImageNet-100 (VAE latents, $d{=}1024$, $C{=}100$, boundary experiment only). All datasets are public and used under their original terms. Each encoder is a convolutional autoencoder trained once per dataset (Adam, $10^{-3}$, MSE reconstruction, no KL or adversarial term) and then frozen, so every arm sees identical latents; the test split is held out for all quality metrics. For the FFHQ qualitative figures and the pixel-FID measurements we additionally fine-tune only the decoder (LPIPS $+\,0.1\,\ell_1$); the encoder, and therefore all latents, checkpoints, and quantitative numbers, are unchanged.

\paragraph{StyleGAN2 $\mathcal W$-space setting.} \Cref{fig:hero} and the 64-member merge (\cref{fig:kmergelaw}) use generators trained in the 512-dimensional $\mathcal W$ space of the frozen public StyleGAN2-ADA networks \citep{karras2020ada} (AFHQ cat, dog and wild \citep{choi2020starganv2}, FFHQ-256, MetFaces). The data are 60k $\mathcal W$ codes drawn from each mapping network. Members train on disjoint shards with the trainer and hyperparameters of \cref{tab:hparams}, and images are rendered by the frozen synthesis network ($\psi=1$, constant noise).

\paragraph{Drifting-B fine-tunes.} The experiments of \cref{sec:drift} start from the released 133M-parameter Drifting-B checkpoint \citep{deng2026drifting}. Four clients fine-tune it on AFHQ, either on IID shards or on one coat-color group each, with ordinary or tangent (linearized) updates \citep{ortizjimenez2023tangent}. FID is computed at $n=1000$ and $n=5000$ against AFHQ images.

\subsection{Evaluation Metrics}

Unless noted, quality is reported per class and averaged. Let $\{x_i\}$ be generated samples and $\{y_j\}$ held-out real samples.

\paragraph{Earth Mover's Distance (EMD).} The exact discrete optimal-transport cost, computed by linear programming (POT, no entropic approximation) on $500$ generated versus $500$ held-out latents per class with uniform marginals,
\begin{equation}
\mathrm{EMD}(P,Q)=\min_{\pi\in\Pi(P,Q)}\ \textstyle\sum_{i,j}\pi_{ij}\,\|x_i-y_j\|_2 ,
\end{equation}
reported as the mean over classes.

\paragraph{FID and KID.} Computed with clean-FID \citep{parmar2022aliased} on $5000$ generated latents decoded to pixels against $5000$ decoded held-out latents. FID is the Fr\'echet distance between Gaussian fits,
\begin{equation}
\mathrm{FID}=\|\mu_r-\mu_g\|_2^2+\tr\!\big(\Sigma_r+\Sigma_g-2(\Sigma_r\Sigma_g)^{1/2}\big),
\end{equation}
and KID \citep{binkowski2018kid} is the (unbiased) squared MMD with the cubic polynomial kernel $\kappa_3(a,b)=(a^{\!\top}b/q+1)^3$, where $q$ is the feature dimension (reported $\times10^3$).

\paragraph{Improved precision and recall.} With 5-nearest-neighbor manifolds on $400$ generated and $400$ held-out latents per class, precision is the fraction of generated samples lying inside the real-data manifold and recall the fraction of real samples inside the generated manifold; precision measures fidelity, recall coverage.

\paragraph{Variance ratio.} $\mathrm{var}=\sigma_{\mathrm{gen}}/\sigma_{\mathrm{real}}$, the ratio of generated to real per-class standard deviation; $1$ matches the data spread and $0$ is total collapse.

\paragraph{Mean map distance and correlation.} On shared noise, for two generators $f_i,f_j$, the mean map distance is
\begin{equation}
D(f_i,f_j)=\frac{\E_\varepsilon\|f_i(\varepsilon)-f_j(\varepsilon)\|_2}{\sqrt{d}\,\sigma_{\mathrm{data}}},\qquad
\bar\rho=\tbinom{k}{2}^{-1}\!\sum_{i<j}\rho_{ij},
\label{eq:mean-map-distance}
\end{equation}
with $\rho_{ij}=\E\langle f_i-\mu,f_j-\mu\rangle/\sigma^2$. \Cref{tab:mapdist} reports this first-moment distance; the relation $D^2=2(\sigma^2/\sigma_c^2)(1-\rho)$ holds only for the centered, root-mean-square distance of \cref{eq:map-distance}.

\paragraph{Retention.} Against the free reference null, $\mathrm{ret}=(q_{\mathrm{ref}}-q_{\mathrm{merge}})/(q_{\mathrm{ref}}-q_{\mathrm{end}})$: $100\%$ keeps all learned improvement, $\le0\%$ is no better than the reference, $>100\%$ beats the members.

\paragraph{Mode-mass entropy and head distance.} For heterogeneity, $\mathrm{Ent}=-\sum_m p_m\log p_m$ where $p_m$ is the fraction of generated samples nearest mode centroid $m$; and the public head distance $d_K^2(W^{(i)},W^{(j)};c)=\tr[\Delta W_c K_c\Delta W_c^{\!\top}]$ with $K_c=\E_\varepsilon[\phi\phi^{\!\top}]$ (\cref{thm:kmetric}).

\subsection{Statistical Protocol}

Every averaged quantity is reported as mean\,$\pm$\,std; \cref{tab:protocol} states what the spread is taken over in each case. A cell without $\pm$ is exact by construction (the $k{=}N$ soup is the only subset that exists; the Bures reference is a deterministic function of the data; ``pooled $=100\%$'' is a definition), never a missing measurement. Evaluation noise is fixed across all arms (a single named generator seed), so arms are compared through the same noise and map differences are not sampling noise.

\begin{table}[!htbp]
\caption{What each reported $\pm$ is computed over. Seeds control both initialization and data order.}
\label{tab:protocol}
\centering
\small
\begin{tabular}{ll}
\toprule
Spread taken over & Used for \\
\midrule
Independently trained models & member quality, precision/recall \\
Bootstrapped $k$-model subsets & merge statistics \\
Disjoint $k$-model groups & pixel FID/KID headline \\
Model pairs & map distance $D$, correlation $\bar\rho$ \\
Independent replications & federated, DP, mode-split \\
\bottomrule
\end{tabular}
\end{table}

\paragraph{Compute.} NVIDIA A100 (80\,GB) nodes, CUDA 12.6, PyTorch 2.7.1, Python 3.12. A latent-space generator trains in about a minute at $d{=}64$ and a few minutes at $d{=}256$; the ${\sim}120$ trained generators are the bulk of the project (a few GPU-hours), and the full table suite reproduces in roughly $1.5$ hours from checkpoints on one A100.

\paragraph{Communication and deployment.} \Cref{tab:params} lists what each client sends, what is stored frozen and what is deployed, and \cref{tab:moments} lists the per-class moments used by each federated experiment.

\begin{table}[!htbp]
\centering\small
\caption{Parameters sent, stored frozen and deployed (FFHQ, $d=256$, $k=4$). CLRG sends only the linear head; the features $\phi$ are regenerated from the public seed.}
\label{tab:params}
\begin{adjustbox}{max width=\linewidth}
\begin{tabular}{lrrrrrrrr}
\toprule
FFHQ, $k{=}4$ & Sent (M) & Frozen (M) & Deployed (M) & vs. ensemble & EMD & P & R & Var \\
\midrule
Standard generator, ensemble of 4 & 4$\times$0.28 & -- & 1.12 & 1.00$\times$ & 53.46 & 0.438 & 0.345 & 1.000 \\
Free reference ($W{=}0$) & 0 & -- & -- & -- & 52.02 & 0.309 & 0.725 & 0.996 \\
CLRG, width 512 & 0.13 & 0.48 & 0.61 & 0.54$\times$ & 50.73 & 0.384 & 0.661 & 0.969 \\
CLRG, width 1024 & 0.26 & 1.41 & 1.67 & 1.49$\times$ & 50.55 & 0.398 & 0.652 & 0.965 \\
CLRG, width 2048 & 0.52 & 4.85 & 5.38 & 4.79$\times$ & 49.98 & 0.444 & 0.610 & 0.949 \\
\bottomrule
\end{tabular}

\end{adjustbox}
\end{table}

\begin{table}[!htbp]
\centering\small
\caption{Per-class moments $(\mu_c,\Sigma_c)$ used by each federated experiment.}
\label{tab:moments}
\begin{adjustbox}{max width=\linewidth}
\begin{tabular}{lll}
\toprule
Federated run & Moments used & Training flags \\
\midrule
Class-disjoint pairs, $k{=}5$ (Tab.~5) & Full split & own\_classes, no shard \\
Class-disjoint singletons, $k{=}10$ & Full split & own\_classes, no shard \\
Overlap, 2 clients per class, $k{=}20$ & Local (half of each class) & own\_classes + shard j\%2:2 \\
Dirichlet(0.3) label skew, $k{=}10$ & Local (1/10 of each class) & class\_probs + shard j:10 \\
Dirichlet(0.1/1/10) label skew, $k{=}10$ & Local (1/10 of each class) & class\_probs + shard j:10 \\
Dirichlet, standard partition (3 draws) & Full split (pooled, one setup round) & shared\_moments + train\_idx \\
\bottomrule
\end{tabular}

\end{adjustbox}
\end{table}

\FloatBarrier

\section{Extended Tables}
\label{app:tables}

This section reports the full results behind the claims of the main paper, with error bars and the quantity each $\pm$ is computed over (\cref{tab:protocol}). In columns marked $\uparrow$/$\downarrow$, \textbf{bold} marks the best and \underline{underline} the second best merging method (best only when two are ranked); reference, member and centralized rows, and collapsed merges (recall $<0.05$ or variance ratio $<0.6$), are not ranked.

\FloatBarrier
\subsection{Variance Law and Map Distance}
\label{app:tab-law}
\Cref{tab:law-appendix} extends \cref{tab:law} to the weight average: every function average follows \cref{thm:law}, but only the CLRG weight average does. Independently trained generators match in marginal quality yet differ as maps (\cref{tab:mapdist}), and averaging any single layer of such networks already loses most of the variance (\cref{tab:partial}).

\begin{table*}[!htbp]
\caption{Collapse--bagging law for function and weight averages (FFHQ $d=256$, $k=4$, shared noise, 5 runs per arm). Every function average matches the prediction $(1+(k-1)\bar\rho)/k$; only the CLRG weight average does.}
\label{tab:law-appendix}
\centering
\small
\setlength{\tabcolsep}{3pt}
\begin{tabular}{lccccc}
\toprule
Method & $\bar\rho$ & Pred. & Fn-avg & Wt-avg & $\max\Vert$fn$-$wt$\Vert$ \\
\midrule
Standard generator, indep.\ init & $+0.000$ & 0.250 & 0.250 & 0.000 & $2.8$ \\
Standard generator, shared init & $+0.259$ & 0.444 & 0.444 & 0.467 & $1.4$ \\
\midrule
CLRG (ours) & $+0.908$ & 0.931 & 0.931 & 0.931 & $<10^{-6}$ \\
\bottomrule
\end{tabular}
\end{table*}

\begin{table}[!htbp]
\caption{Marginal quality (EMD) and mean map distance $D$ (\cref{eq:mean-map-distance}; shared noise, mean $\pm$ std over model pairs).}
\label{tab:mapdist}
\centering
\small
\begin{tabular}{lccc}
\toprule
Method & Marginal EMD $\downarrow$ & Map dist.\ $D$ $\downarrow$ & Pairs \\
\midrule
Standard generator ($d{=}64$)  & 31.43{\tiny$\pm$.34} & 1.19{\tiny$\pm$.02} & 28 \\
Standard generator ($d{=}128$) & 74.54{\tiny$\pm$.22} & 1.19{\tiny$\pm$.02} & 28 \\
\midrule
CLRG ($d{=}64$) & 31.56{\tiny$\pm$.12} & \textbf{0.31{\tiny$\pm$.00}} & 120 \\
CLRG ($d{=}128$) & 75.41{\tiny$\pm$.22} & \textbf{0.28{\tiny$\pm$.00}} & 28 \\
\bottomrule
\end{tabular}
\end{table}

\begin{table}[!htbp]
\centering\small
\caption{Averaging one layer at a time across four Standard generators, with the remaining layers taken from one anchor network ($d=64$).}
\label{tab:partial}
\begin{adjustbox}{max width=\linewidth}
\begin{tabular}{lrrrr}
\toprule
Layers averaged over 4 networks & Var (indep.) & EMD (indep.) & Var (shared init) & EMD (shared init) \\
\midrule
None (one network) & 1.002 & 31.44 & 1.007 & 31.46 \\
\midrule
Class embedding only & 1.021 & 34.98 & 1.007 & 31.45 \\
Input layer only & 0.246 & 37.30 & 0.955 & 30.32 \\
Hidden layer 1 only & 0.137 & 41.92 & 0.989 & 30.87 \\
Hidden layer 2 only & 0.019 & 50.22 & 0.983 & 30.69 \\
Output layer only & 0.370 & 33.18 & 1.003 & 31.32 \\
\midrule
Embedding + input & 0.249 & 38.33 & 0.955 & 30.32 \\
Embedding + input + hidden 1 & 0.052 & 47.40 & 0.948 & 30.09 \\
All but output & 0.009 & 50.40 & 0.935 & 29.70 \\
Hidden 2 + output & 0.009 & 50.47 & 0.982 & 30.65 \\
All but embedding and input & 0.006 & 50.44 & 0.972 & 30.29 \\
All layers & 0.005 & 50.48 & 0.933 & 29.58 \\
\bottomrule
\end{tabular}

\end{adjustbox}
\end{table}

\FloatBarrier
\subsection{Post-hoc Alignment}
\label{app:tab-align}
Neither permutation matching, REPAIR nor GAN-Cocktail-style fine-tuning recovers the recall lost by averaging Standard generators (\cref{tab:rebasin}). With REPAIR, EMD is restored while recall stays near zero, so EMD alone would rank this collapsed merge next to CLRG (\cref{tab:repair}).

\begin{table}[!htbp]
\centering\small
\caption{Post-hoc alignment of Standard generators (CIFAR $d=64$, $k=4$; mean $\pm$ std over 8 bootstrapped subsets): Git Re-Basin \citep{ainsworth2023git}, REPAIR \citep{jordan2023repair} and GAN-Cocktail-style matching with fine-tuning \citep{avrahami2022gancocktail}.}
\label{tab:rebasin}
\begin{adjustbox}{max width=\linewidth}
\begin{tabular}{lrrrr}
\toprule
Method (CIFAR $d{=}64$, $k{=}4$) & Var & P$\uparrow$ & R$\uparrow$ & Merged EMD$\downarrow$ \\
\midrule
Naive average & 0.005\std{0.000} & 1.000\std{0.000} & 0.000\std{0.000} & 50.42\std{0.04} \\
Git Re-Basin, weight matching & 0.046\std{0.003} & 1.000\std{0.000} & 0.000\std{0.000} & 47.78\std{0.26} \\
Git Re-Basin, activation matching & 0.048\std{0.004} & 1.000\std{0.000} & 0.000\std{0.000} & 47.34\std{0.43} \\
Weight matching + REPAIR & 0.514\std{0.015} & 0.990\std{0.002} & 0.008\std{0.004} & 31.19\std{0.95} \\
Activation matching + REPAIR & 0.465\std{0.016} & 0.993\std{0.003} & 0.003\std{0.003} & 30.56\std{1.03} \\
GAN-Cocktail-style (weight matching + fine-tuning) & 0.985\std{0.009} & \textbf{0.853}\std{0.008} & 0.199\std{0.012} & 30.41\std{0.27} \\
\midrule
CLRG merge (ours) & 0.929\std{0.001} & 0.671\std{0.004} & \textbf{0.655}\std{0.003} & \textbf{30.29}\std{0.06} \\
Individual members & 1.002\std{0.003} & 0.730\std{0.005} & 0.352\std{0.001} & 31.44\std{0.11} \\
\bottomrule
\end{tabular}

\end{adjustbox}
\end{table}

\begin{table}[!htbp]
\centering\small
\caption{Merging with REPAIR \citep{jordan2023repair} at $d=64$ ($k=4$; companion to \cref{tab:money}).}
\label{tab:repair}
\begin{adjustbox}{max width=\linewidth}
\begin{tabular}{lrrrrrr}
\toprule
Method ($d{=}64$) & P$\uparrow$ & R$\uparrow$ & Var & Endpoint$\downarrow$ & Merged$\downarrow$ & Retention$\uparrow$ \\
\midrule
Standard generator, naive average & 1.000\std{0.000} & 0.000\std{0.000} & 0.00 & 31.43\std{0.34} & 50.46\std{0.07} & $-$1578\std{175\%} \\
Bures, trained-hidden & 0.504\std{0.005} & \textbf{0.732}\std{0.002} & 1.01 & 31.20\std{0.05} & 32.80\std{0.03} & $-$15\std{2\%} \\
Re-Basin (activation) + REPAIR & 0.993\std{0.003} & 0.003\std{0.003} & 0.46 & 31.44\std{0.11} & 30.56\std{1.03} & 176\std{85\%} \\
GAN-Cocktail-style (weight matching + fine-tuning) & \textbf{0.853}\std{0.008} & 0.199\std{0.012} & 0.99 & 31.44\std{0.11} & \underline{30.41}\std{0.27} & \underline{189}\std{14\%} \\
CLRG (ours) & \underline{0.670}\std{0.004} & \underline{0.654}\std{0.004} & 0.93 & 31.56\std{0.12} & \textbf{30.29}\std{0.05} & \textbf{223}\std{9\%} \\
\bottomrule
\end{tabular}

\end{adjustbox}
\end{table}

\FloatBarrier
\subsection{Sample Quality}
\label{app:tab-quality}
Retention holds across latent dimensions (\cref{tab:dims}). In latent space, the CLRG merge improves precision over its members (\cref{tab:pr}); in pixel space, it improves FID over both its members and the reference in every merge (\cref{tab:fid,tab:fidsep}). On FFHQ, merging more models moves the merge further toward precision (\cref{tab:ffhqref}).

\begin{table}[!htbp]
\caption{Retention across latent dimension (mean $\pm$ std over bootstrapped 4-model merges).}
\label{tab:dims}
\centering
\small
\begin{tabular}{lcc}
\toprule
Dataset / dim & Trained-hidden & CLRG ret.\ $\uparrow$ \\
\midrule
CIFAR $d{=}64$ ($N{=}16/8$) & $-15\%${\tiny$\pm$2} & $\mathbf{+223\%}${\tiny$\pm$9} \\
CIFAR $d{=}128$ ($N{=}8$)  & $-20\%${\tiny$\pm$2} & $\mathbf{+249\%}${\tiny$\pm$7} \\
\bottomrule
\end{tabular}
\end{table}

\begin{table*}[!htbp]
\caption{Improved precision and recall in latent space (5 nearest neighbors; merges over 20 bootstrapped 4-model subsets, members over all runs).}
\label{tab:pr}
\centering
\small
\begin{tabular}{lcccc}
\toprule
Method & Merge P $\uparrow$ & Merge R $\uparrow$ & Member P & Member R \\
\midrule
Standard generator ($d{=}64$)  & 1.000 & 0.000 & 0.731 & 0.353 \\
Standard generator ($d{=}128$) & 1.000 & 0.000 & 0.698 & 0.303 \\
Trained-hidden ($d{=}64$) & 0.504 & \textbf{0.732} & 0.596 & 0.697 \\
Bures reference (free)         & 0.567 & 0.739 & ---   & ---   \\
\midrule
CLRG ($d{=}64$) & \textbf{0.670}{\tiny$\pm$.004} & 0.654{\tiny$\pm$.004} & 0.591 & 0.694 \\
CLRG ($d{=}128$) & 0.610{\tiny$\pm$.006} & 0.630{\tiny$\pm$.004} & 0.523 & 0.667 \\
\bottomrule
\end{tabular}
\end{table*}

\begin{table}[!htbp]
\centering\small
\caption{Pixel-space evaluation on decoded CIFAR latents (clean-FID and KID, $n=5000$; merges: mean $\pm$ std over bootstrapped 4-model merges; members: all runs).}
\label{tab:fid}
\begin{adjustbox}{max width=\linewidth}
\begin{tabular}{lrrrrr}
\toprule
Method & FID$\downarrow$ & KID$\times10^3$$\downarrow$ & P$\uparrow$ & R$\uparrow$ & Var \\
\midrule
\multicolumn{6}{l}{\emph{CIFAR $d{=}64$ ($N{=}16$, FID floor 4.24):}} \\
Bures reference (free) & 16.71 & 5.53 & 0.567 & 0.744 & 1.01 \\
Individual members & 15.89\std{0.28} & 4.98\std{0.23} & 0.590 & 0.694 & 0.95 \\
CLRG merge (ours) & 15.28\std{0.14} & 4.35\std{0.07} & 0.669 & 0.655 & 0.93 \\
\multicolumn{6}{l}{\emph{CIFAR $d{=}128$ ($N{=}8$, FID floor 4.76):}} \\
Bures reference (free) & 22.64 & 9.50 & 0.502 & 0.721 & 1.01 \\
Individual members & 22.06\std{0.28} & 9.12\std{0.23} & 0.518 & 0.667 & 0.95 \\
CLRG merge (ours) & 21.34\std{0.10} & 8.29\std{0.09} & 0.607 & 0.627 & 0.93 \\
\bottomrule
\end{tabular}

\end{adjustbox}
\end{table}

\begin{table}[!htbp]
\centering\small
\caption{FID gain of each merge over the mean of its own members (positive: the merge is better), per group of \cref{tab:fid}.}
\label{tab:fidsep}
\begin{adjustbox}{max width=\linewidth}
\begin{tabular}{lrrr}
\toprule
Setting & Groups & Wins & Paired FID gain$\uparrow$ \\
\midrule
$d{=}64$, disjoint & 4 & 4/4 & +0.60\std{0.04} ($15.3\sigma$) \\
$d{=}64$, bootstrapped & 10 & 10/10 & +0.63\std{0.07} ($8.7\sigma$) \\
$d{=}128$, disjoint & 2 & 2/2 & +0.71\std{0.03} ($20.7\sigma$) \\
$d{=}128$, bootstrapped & 10 & 10/10 & +0.72\std{0.04} ($20.1\sigma$) \\
\midrule
All CLRG merges & 26 & 26/26 &  \\
\bottomrule
\end{tabular}

\end{adjustbox}
\end{table}

\begin{table}[!htbp]
\centering\small
\caption{CLRG merges against the free Bures reference on FFHQ ($d=256$, width 2048, 16 runs; mean $\pm$ std over merges; $k=16$ is a single merge).}
\label{tab:ffhqref}
\begin{adjustbox}{max width=\linewidth}
\begin{tabular}{lrrrr}
\toprule
FFHQ $d{=}256$, CLRG $w{=}2048$ & P$\uparrow$ & R$\uparrow$ & EMD$\downarrow$ & Var \\
\midrule
Bures reference (free) & 0.309 & 0.725 & 52.02 & 0.996 \\
Individual members ($N{=}16$) & 0.231\std{0.015} & 0.668\std{0.009} & 53.44\std{0.29} & 0.989 \\
CLRG merge, $k=2$ & 0.352\std{0.011} & 0.633\std{0.004} & 51.25\std{0.16} & 0.964 \\
CLRG merge, $k=4$ & 0.444\std{0.010} & 0.610\std{0.007} & 49.98\std{0.08} & 0.949 \\
CLRG merge, $k=8$ & 0.491\std{0.008} & 0.602\std{0.002} & 49.41\std{0.04} & 0.942 \\
CLRG merge, $k=16$ (one merge) & 0.518 & 0.593 & 49.12 & 0.939 \\
\bottomrule
\end{tabular}

\end{adjustbox}
\end{table}

\FloatBarrier
\subsection{Mechanism and Ablations}
\label{app:tab-mech}
Mergeability requires shared coordinates for both the trunk and the head (\cref{tab:gate1}); shared seeds suffice only in the easier CIFAR setting (\cref{tab:seeds}). \Cref{tab:ablation,tab:refablation} ablate the CLRG components and the reference, and \cref{tab:encoder} shows that a public encoder trained on different data costs only its larger reconstruction floor.

\begin{table*}[!htbp]
\caption{Which shared component makes generators mergeable ($d=64$, IID, $k=4$). $^{*}$Low EMD at reduced variance.}
\label{tab:gate1}
\centering
\small
\setlength{\tabcolsep}{3pt}
\begin{tabular}{lccc}
\toprule
Method ($d{=}64$, IID, $k{=}4$) & Merged EMD $\downarrow$ & Var & $N$ \\
\midrule
Independent init & 50.46 & 0.005 & 8 \\
Shared full init & \textbf{29.57} & 0.932 & 8 \\
Shared hidden, indep.\ head & 44.04 & 0.107 & 8 \\
Frozen trunk, indep.\ head & 27.68$^{*}$ & 0.628 & 8 \\
\midrule
CLRG (ours) & 30.29 & 0.929 & 16 \\
\bottomrule
\end{tabular}
\end{table*}

\begin{table}[!htbp]
\centering\small
\caption{Sharing more randomness between Standard generators: a shared initialization, and additionally a shared noise and minibatch stream (each member keeps its own shard).}
\label{tab:seeds}
\begin{adjustbox}{max width=\linewidth}
\begin{tabular}{lrrrrr}
\toprule
Method & P$\uparrow$ & R$\uparrow$ & Var & Merged EMD$\downarrow$ & Retention$\uparrow$ \\
\midrule
\multicolumn{6}{l}{\emph{FFHQ $d{=}256$, one merge of $k{=}4$ models trained on disjoint IID shards:}} \\
Independent initialization & 1.000 & 0.000 & 0.002 & 51.64 & --- \\
Shared initialization & 0.876 & 0.006 & 0.694 & 42.97 & --- \\
Shared initialization and shared training seed & 0.709 & 0.023 & 0.819 & 46.00 & --- \\
CLRG (ours) & 0.445 & 0.614 & 0.949 & 50.05 & --- \\
\midrule
\multicolumn{6}{l}{\emph{CIFAR $d{=}64$, one merge of $k{=}4$ models trained on disjoint IID shards:}} \\
Independent initialization & --- & --- & 0.005 & 50.50 & $-$1386\% \\
Shared initialization & --- & --- & 0.896 & \textbf{28.59} & \textbf{273\%} \\
Shared initialization and shared training seed & --- & --- & 0.931 & \underline{29.26} & 235\% \\
CLRG (ours) & --- & --- & 0.926 & 30.15 & \underline{243\%} \\
\bottomrule
\end{tabular}

\end{adjustbox}
\end{table}

\begin{table}[!htbp]
\caption{Ablation of the CLRG components ($d=64$, $k=4$; endpoint EMD $\approx31.5$ for all rows).}
\label{tab:ablation}
\centering
\small
\begin{tabular}{cccccc}
\toprule
Ref & Frozen $\phi$ & Seed & Linear & Merged$\downarrow$ & Retention$\uparrow$ \\
\midrule
Diag & \checkmark & \checkmark & \checkmark & \textbf{30.28} & \underline{$+106\%$} \\
Bures & \checkmark & $\times$ & \checkmark & 34.96 & $-237\%$\std{7} \\
Bures & $\times$ & --- & $\times$ & 32.80\std{.03} & $-15\%$\std{2} \\
None & $\times$ & $\times$ & $\times$ & 50.46\std{.07} & $-1578\%$\std{175} \\
\midrule
Bures & \checkmark & \checkmark & \checkmark & \underline{30.29}\std{.05} & $\mathbf{+223\%}$\std{9} \\
\bottomrule
\end{tabular}
\end{table}

\begin{table}[!htbp]
\centering\small
\caption{Reference ablation with the same features and head: CIFAR $d=64$ (top) and FFHQ $d=256$ (bottom).}
\label{tab:refablation}
\begin{adjustbox}{max width=\linewidth}
\begin{tabular}{lrrrr}
\toprule
Reference (CIFAR $d{=}64$, $k{=}4$) & $N$ & Merged EMD$\downarrow$ & Var & Retention$\uparrow$ \\
\midrule
Bures & 16 & \underline{30.29}\std{0.05} & 0.929\std{0.001} & \textbf{223}\std{9\%} \\
Diagonal & 8 & \textbf{30.28}\std{0.04} & 0.926\std{0.000} & \underline{106}\std{0\%} \\
Mean only & 8 & 30.36\std{0.03} & 0.928\std{0.000} & 103\std{0\%} \\
None & 8 & 25.68\std{0.16} & 0.547\std{0.004} & 126\std{1\%} \\
\bottomrule
\end{tabular}

\end{adjustbox}

\vspace{6pt}
\begin{adjustbox}{max width=\linewidth}
\begin{tabular}{lrrrr}
\toprule
Reference (FFHQ $d{=}256$, $k{=}4$) & P$\uparrow$ & R$\uparrow$ & Var & Merged EMD$\downarrow$ \\
\midrule
Bures & \textbf{0.446}\std{0.002} & \textbf{0.613}\std{0.002} & 0.949 & \textbf{49.97}\std{0.03} \\
Diagonal & \underline{0.125}\std{0.004} & \underline{0.611}\std{0.002} & 0.921 & \underline{52.81}\std{0.03} \\
Mean only & 0.000\std{0.000} & 0.600\std{0.003} & 0.991 & 64.59\std{0.05} \\
None & 1.000\std{0.000} & 0.000\std{0.000} & 0.510 & 38.53\std{0.29} \\
\bottomrule
\end{tabular}

\end{adjustbox}
\end{table}

\begin{table}[!htbp]
\centering\small
\caption{One-round CLRG pixel FID with the autoencoder trained on CIFAR-10 or on CIFAR-100 only (10,000 samples against the CIFAR-10 test set).}
\label{tab:encoder}
\begin{adjustbox}{max width=\linewidth}
\begin{tabular}{lrrr}
\toprule
One-round CLRG, pixel FID$\downarrow$ & CIFAR-10 encoder & CIFAR-100 encoder & Cost \\
\midrule
$k{=}5$ disjoint & 128.0 & 136.0 & +8.0 \\
$k{=}10$ disjoint & 128.7 & 135.1 & +6.5 \\
Dirichlet $\alpha{=}0.1$ & 128.8 & 135.9 & +7.2 \\
Dirichlet $\alpha{=}0.3$ & 128.8 & 136.3 & +7.5 \\
Dirichlet $\alpha{=}1$ & 129.1 & 136.6 & +7.4 \\
\midrule
Autoencoder floor (test reconstructions) & 112.5 & 120.3 & +7.7 \\
Autoencoder test MSE ($\times10^{-3}$) & 7.72 & 7.94 & +0.22 \\
\bottomrule
\end{tabular}

\end{adjustbox}
\end{table}

\FloatBarrier
\subsection{Federated Composition and Privacy}
\label{app:tab-fed}
With disjoint-class clients, per-class CLRG heads retain about two to three times more of the gain than a nonlinear head with a shared initialization (\cref{tab:headdisjoint}). Under a same-class mode split, the count-weighted mixture recovers the mode entropy that averaging loses (\cref{tab:modesplit}), and the merge remains effective when the released moments are privatized (\cref{tab:privacy}). \Cref{tab:regimes} summarizes the resulting operating regimes.

\begin{table}[!htbp]
\centering\small
\caption{Disjoint-class clients (5 clients, 3 runs): per-class CLRG heads against a nonlinear head with a shared initialization.}
\label{tab:headdisjoint}
\begin{adjustbox}{max width=\linewidth}
\begin{tabular}{lrrr}
\toprule
Method & Merged EMD$\downarrow$ & Gain over reference$\uparrow$ & Var \\
\midrule
\multicolumn{4}{l}{\emph{CIFAR $d{=}64$, 5 clients with disjoint class pairs (3 runs; reference EMD 32.59):}} \\
CLRG, per-class heads (average) & \textbf{31.61}\std{0.10} & \textbf{0.99}\std{0.10} & 0.952 \\
Nonlinear head, shared init (average) & \underline{32.25}\std{0.00} & \underline{0.34}\std{0.00} & 1.000 \\
Nonlinear head, class-aware merge & \underline{32.25}\std{0.00} & \underline{0.34}\std{0.00} & --- \\
Gain ratio, CLRG / nonlinear (average) &  & 2.9$\times$ (2.5--3.3) &  \\
\multicolumn{4}{l}{\emph{CIFAR $d{=}128$, 5 clients with disjoint class pairs (3 runs; reference EMD 77.20):}} \\
CLRG, per-class heads (average) & \textbf{75.23}\std{0.04} & \textbf{1.98}\std{0.04} & 0.947 \\
Nonlinear head, shared init (average) & \underline{76.31}\std{0.03} & \underline{0.89}\std{0.03} & 0.995 \\
Nonlinear head, class-aware merge & \underline{76.31}\std{0.03} & \underline{0.89}\std{0.03} & --- \\
Gain ratio, CLRG / nonlinear (average) &  & 2.2$\times$ (2.1--2.3) &  \\
\bottomrule
\end{tabular}

\end{adjustbox}
\end{table}

\begin{table*}[!htbp]
\caption{Same-class mode split (3 clients, one $k$-means mode of every class each; true test entropy 0.991, max $\log 3$).}
\label{tab:modesplit}
\centering
\small
\setlength{\tabcolsep}{2.5pt}
\begin{tabular}{lccc}
\toprule
Aggregator & Entropy $\uparrow$ & EMD $\downarrow$ & Var \\
\midrule
Count-weighted average & 0.333 & 50.14 & 0.874 \\
Pooled (centralized) & 1.024 & 30.89 & 0.943 \\
\midrule
Count-weighted mixture (ours) & \textbf{1.087} & \textbf{32.08} & 1.011 \\
\bottomrule
\end{tabular}
\end{table*}

\begin{table}[!htbp]
\centering\small
\caption{Differentially private release of the per-class moments only (Gaussian mechanism \citep{dwork2014algorithmic}, $\delta=10^{-5}$; mean $\pm$ std over 3 noise draws). The trained heads are not privatized.}
\label{tab:privacy}
\begin{adjustbox}{max width=\linewidth}
\begin{tabular}{lrrrrr}
\toprule
DP release of moments & Reference EMD & Endpoint & Merged $\downarrow$ & Retention $\uparrow$ & Var \\
\midrule
$\epsilon=\infty$ (no noise) & 32.59 & 31.56\std{0.12} & 30.29\std{0.05} & 223\std{9} & 0.929\std{0.001} \\
$\epsilon=8$ & 33.66\std{0.06} & 31.42\std{0.01} & 29.86\std{0.01} & 169\std{2} & 0.924\std{0.0001} \\
$\epsilon=1$ (strong) & 66.81\std{0.44} & 31.45\std{0.05} & 29.20\std{0.04} & 106\std{0.1} & 0.909\std{0.0003} \\
\bottomrule
\end{tabular}

\end{adjustbox}
\end{table}

\begin{table}[!htbp]
\caption{Operating regimes: the heterogeneity structure determines the parameter geometry and the appropriate one-round operator.}
\label{tab:regimes}
\centering
\small
\begin{tabular}{llll}
\toprule
Heterogeneity & Geometry & Operator & Result \\
\midrule
IID / replicated & shared optimum & average & $1/k$ gain \\
disjoint classes & distinct heads & average & $\approx$ pooled \\
same-class modes & shared-$W_c$ conflict & mix & $\approx$ pooled \\
nested & both & cluster both & see text \\
\bottomrule
\end{tabular}
\end{table}

\FloatBarrier
\subsection{Merging at 133M}
\label{app:tab-133m}
\Cref{tab:driftall} lists every client and weight average of the fine-tuning experiments in \cref{sec:drift}: a non-IID client generates mostly its own type, and the average restores the population mix. \Cref{tab:coupling} compares the measured coupling with the law and the floor, \cref{tab:tangent} reports exact merging with tangent updates, and \cref{tab:contrast} shows the collapse of separately trained StyleGAN2 generators.

\begin{table}[!htbp]
\centering\small
\caption{All clients, weight averages and centralized models for the 133M fine-tunes of \cref{sec:drift} (FID and KID at $n=1000$, and at $n=5000$ where available), with the share of samples in each appearance group.}
\label{tab:driftall}
\begin{adjustbox}{max width=\linewidth}
\begin{tabular}{lrrrrr}
\toprule
Run & FID ($n{=}1000$) & KID ($n{=}1000$) & FID ($n{=}5000$) & Own group & Group-share TV \\
\midrule
\multicolumn{6}{l}{\emph{Cats}} \\
Pretrained parent & 67.18 & 0.0382 & 59.15 & -- & 0.133 \\
\midrule
\multicolumn{6}{l}{\emph{Cats, IID clients}} \\
Client 0 & 32.14 & 0.0106 & -- & -- & -- \\
Client 1 & 31.24 & 0.0101 & -- & -- & -- \\
Client 2 & 31.43 & 0.0108 & -- & -- & -- \\
Client 3 & 31.35 & 0.0103 & -- & -- & -- \\
Weight average & 31.49 & 0.0104 & 24.04 & -- & 0.075 \\
Centralized training & 31.87 & 0.0104 & 24.44 & -- & 0.082 \\
\midrule
\multicolumn{6}{l}{\emph{Cats, non-IID clients (one cat type each)}} \\
Client 0 & 41.86 & 0.0218 & -- & 72\% & 0.501 \\
Client 1 & 33.38 & 0.0118 & -- & 66\% & 0.291 \\
Client 2 & 45.05 & 0.0240 & -- & 74\% & 0.574 \\
Client 3 & 38.44 & 0.0187 & -- & 74\% & 0.500 \\
Weight average & 33.78 & 0.0118 & 26.22 & -- & 0.131 \\
\midrule
\multicolumn{6}{l}{\emph{Dogs, non-IID clients (one coat color each)}} \\
Client 0 & 105.96 & 0.0887 & -- & 71\% & 0.437 \\
Client 1 & 106.83 & 0.0918 & -- & 62\% & 0.414 \\
Client 2 & 101.54 & 0.0832 & -- & 57\% & 0.283 \\
Client 3 & 108.72 & 0.0799 & -- & 69\% & 0.440 \\
Weight average & 103.74 & 0.0884 & 93.49 & -- & 0.168 \\
Centralized training & 101.50 & 0.0849 & 91.81 & -- & 0.137 \\
\midrule
\multicolumn{6}{l}{\emph{Cat and dog fine-tunes, updates summed}} \\
Evaluated on cats & 31.84 & 0.0116 & -- & -- & -- \\
Evaluated on dogs & 99.97 & 0.0845 & -- & -- & -- \\
\bottomrule
\end{tabular}

\end{adjustbox}
\end{table}

\begin{table}[!htbp]
\centering\small
\caption{The collapse law at 133M for ordinary fine-tunes, with the floor of \cref{cor:floor}.}
\label{tab:coupling}
\begin{adjustbox}{max width=\linewidth}
\begin{tabular}{lrrrrrrr}
\toprule
Clients (4 fine-tunes of one parent) & $\bar\rho$ & Law & Output avg. & Weight avg. & $\Delta_{\mathrm{param}}/\sigma$ & Floor & Kept \\
\midrule
Cats, IID & 0.980 & 0.985 & 0.985 & 1.000 & 0.050 & 0.943 & 1.000 \\
Cats, non-IID & 0.880 & 0.910 & 0.909 & 0.985 & 0.118 & 0.836 & 0.993 \\
Dogs, non-IID & 0.905 & 0.929 & 0.928 & 0.980 & 0.091 & 0.873 & 0.990 \\
\bottomrule
\end{tabular}

\end{adjustbox}
\end{table}

\begin{table}[!htbp]
\centering\small
\caption{Exact merging at 133M with tangent (linearized) updates \citep{ortizjimenez2023tangent} of a frozen backbone.}
\label{tab:tangent}
\begin{adjustbox}{max width=\linewidth}
\begin{tabular}{lrrrrrr}
\toprule
Setting & $\bar\rho$ & Law & Kept (output avg.) & Kept (weight avg.) & $\Delta_{\mathrm{param}}/\sigma$ & FID ($n{=}1000$) \\
\midrule
\multicolumn{7}{l}{\emph{Weight average of the clients (cats)}} \\
IID, $k{=}4$: tangent & 0.990 & 0.992 & 0.992 & 0.992 & $<10^{-4}$ & 53.31 \\
IID, $k{=}4$: ordinary & 0.980 & 0.985 & 0.985 & 1.000 & 0.050 & 31.49 \\
IID, $k{=}8$: tangent & 0.990 & 0.991 & 0.991 & 0.991 & $<10^{-4}$ & 53.70 \\
Non-IID, $k{=}4$: tangent & 0.948 & 0.961 & 0.960 & 0.960 & $<10^{-4}$ & 54.97 \\
Non-IID, $k{=}4$: ordinary & 0.880 & 0.910 & 0.909 & 0.985 & 0.118 & 33.78 \\
\midrule
\multicolumn{7}{l}{\emph{Single fine-tunes and summed updates (FID, $n{=}1000$)}} \\
Pretrained parent (cats) & -- & -- & -- & -- & -- & 67.18 \\
All-data client, cats: tangent & -- & -- & -- & -- & -- & 53.35 \\
All-data client, cats: ordinary & -- & -- & -- & -- & -- & 31.87 \\
All-data client, dogs: tangent & -- & -- & -- & -- & -- & 113.31 \\
All-data client, dogs: ordinary & -- & -- & -- & -- & -- & 101.50 \\
Cat + dog summed, on cats: tangent & -- & -- & -- & -- & -- & 52.91 \\
Cat + dog summed, on cats: ordinary & -- & -- & -- & -- & -- & 31.84 \\
Cat + dog summed, on dogs: tangent & -- & -- & -- & -- & -- & 112.40 \\
Cat + dog summed, on dogs: ordinary & -- & -- & -- & -- & -- & 99.97 \\
\bottomrule
\end{tabular}

\end{adjustbox}
\end{table}

\begin{table}[!htbp]
\centering\small
\caption{Weight averages of public StyleGAN2-ADA FFHQ-256 generators \citep{karras2020ada} trained separately. AB: independent initializations; AD, ADCE: one shared initialization, different data.}
\label{tab:contrast}
\begin{adjustbox}{max width=\linewidth}
\begin{tabular}{lrrrrrr}
\toprule
Weight average of public StyleGAN2-ADA generators & $k$ & $\bar\rho$ & $\Delta_{\mathrm{param}}/\sigma$ & Floor & Kept & FID ($n{=}1000$) \\
\midrule
Members (5 generators, range) & -- & -- & -- & -- & -- & 26.4--32.0 \\
AB: independent initializations & 2 & $-$0.002 & 0.712 & $-$0.006 & 0.098 & 409.6 \\
AD: one shared initialization, different training data & 2 & 0.057 & 0.858 & $-$0.131 & 0.502 & 322.9 \\
ADCE: one shared initialization, different training data & 4 & 0.048 & 0.537 & $-$0.002 & 0.139 & 365.7 \\
\bottomrule
\end{tabular}

\end{adjustbox}
\end{table}

\FloatBarrier

\section{Extended Figures}
\label{app:figures}

\subsection{Merging Independently Trained Generators}
\label{app:fig-merge}
\begin{figure}[!htbp]
\centering
\includegraphics[width=0.6\textwidth]{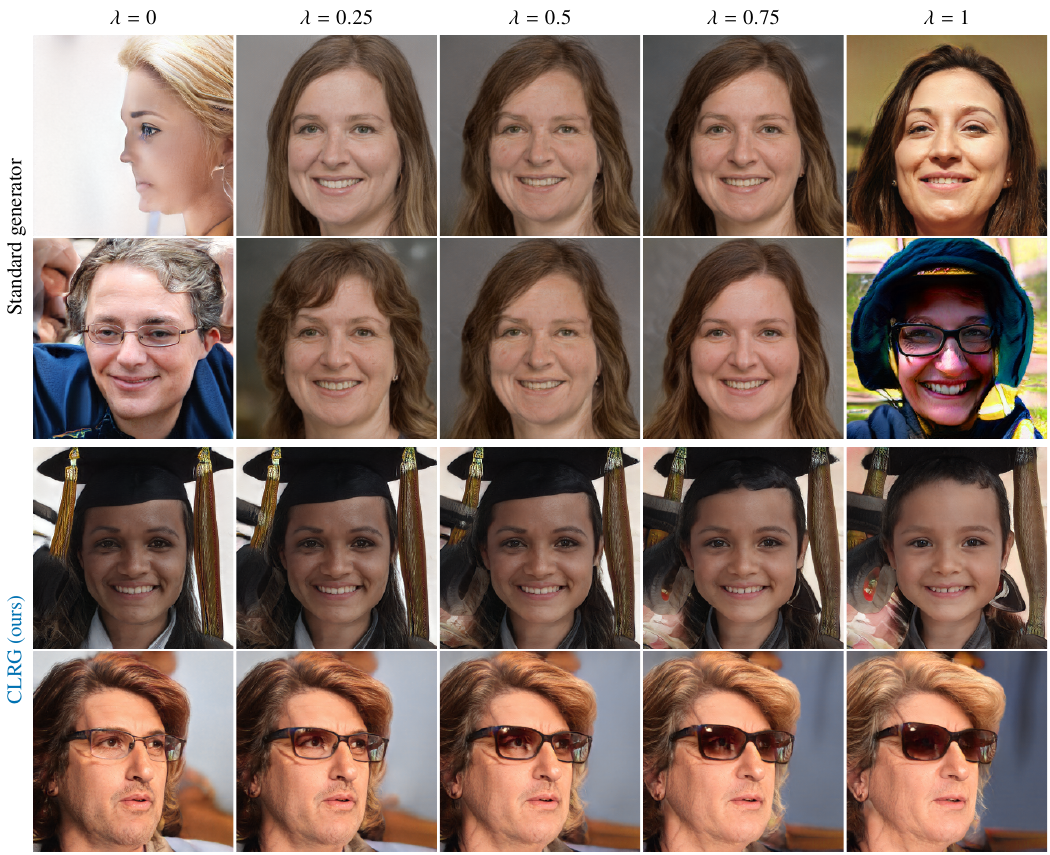}
\caption{Weight interpolation $\alpha W_1+(1-\alpha)W_2$ between two generators trained on disjoint shards (FFHQ, StyleGAN2 $\mathcal W$ space; same noise along each row; Standard top, CLRG bottom). The rows show the two noise vectors, among the first 64 of a fixed seed, on which the endpoints differ most.}
\label{fig:interp}
\end{figure}

\begin{figure}[!htbp]
\centering
\includegraphics[width=\textwidth]{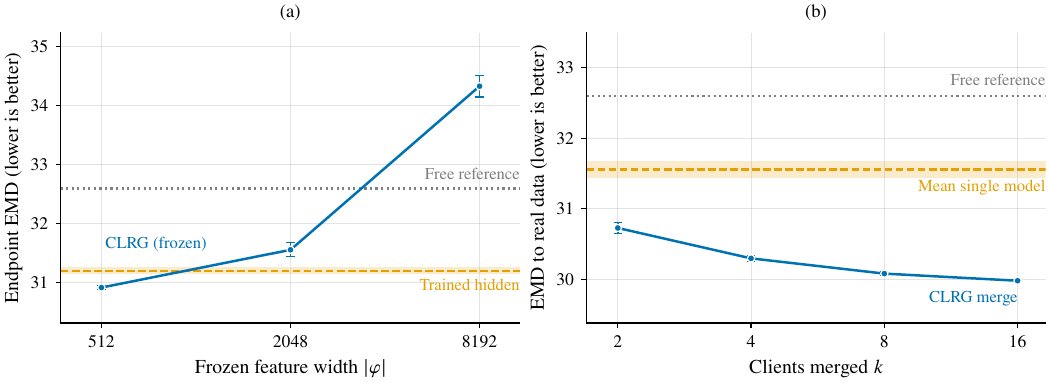}
\caption{(a) Width of the frozen features against a trained hidden layer at a matched budget. (b) Merged EMD against the number $k$ of merged CLRG models ($d=64$, 16 runs), with the fit $a+b/k$ ($R^2=0.9999$; \cref{prop:bagging}).}
\label{fig:width}\label{fig:kscaling}
\end{figure}

Weight interpolation shows the collapse directly: between two Standard generators the samples pass through a single blurred mean, whereas between two CLRG generators they remain sharp (\cref{fig:interp}).  Frozen features cost no quality at a matched budget, and merging more CLRG models improves quality monotonically (\cref{fig:width}).

\begin{figure}[!htbp]
\centering
\includegraphics[width=\textwidth]{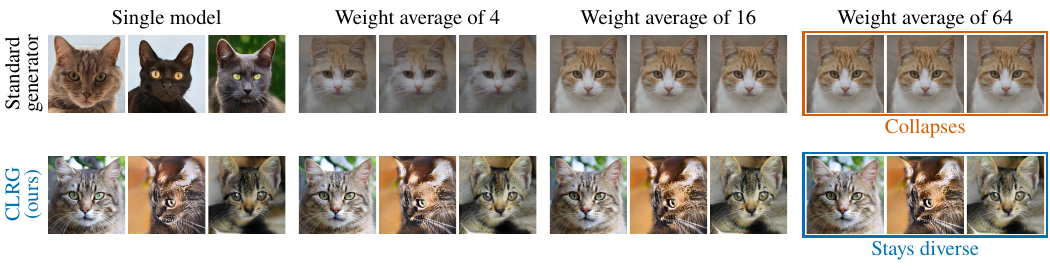}
\caption{Weight averages of up to 64 independently trained generators on the same three noise vectors (AFHQ-cat, StyleGAN2 $\mathcal W$ space; each member trained on $1/64$ of the data; no selection). \emph{Top:} the Standard average blurs already at small $k$ and becomes a constant map. \emph{Bottom:} the CLRG average remains sharp and maps each noise vector to the same cat as a single member (\cref{thm:exact}).}
\label{fig:kmerge}
\end{figure}

\begin{figure}[!htbp]
\centering
\includegraphics[width=\textwidth]{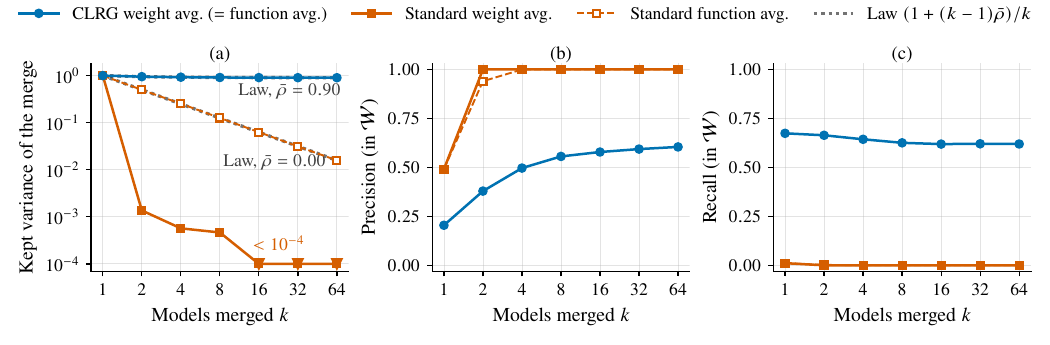}
\caption{Merging up to 64 generators (AFHQ-cat, StyleGAN2 $\mathcal W$ space; each member trained on $1/64$ of the data). (a) Variance kept by the merge: CLRG ($\bar\rho=0.90$) follows the law at every $k$; for Standard generators ($\bar\rho=0$) the function average follows $1/k$ (hollow) and the weight average falls far below it (filled; triangles are clipped at the axis floor). (b, c) Precision and recall in $\mathcal W$ (5 nearest neighbors, 2000 held-out codes).}
\label{fig:kmergelaw}
\end{figure}

\paragraph{Merging 64 generators.} Because $(1+(k-1)\bar\rho)/k=\bar\rho+(1-\bar\rho)/k$, the law of \cref{thm:law} tends to $\bar\rho$ as $k\to\infty$, so correlated members can be merged in any number. We train 64 Standard and 64 CLRG generators in the StyleGAN2 $\mathcal W$ space of AFHQ-cat, each on its own $1/64$ of the data, and weight-average the first $k$ of them (\cref{fig:kmerge,fig:kmergelaw}). The CLRG members are strongly correlated ($\bar\rho=0.90$), and their average follows the law exactly at every $k$; recall stays nearly constant while precision increases, as the independent part of each head's error averages out (\cref{prop:bagging}). Standard members are uncorrelated: their function average decays as $1/k$, as the law predicts, but their weight average falls far below it and becomes a constant map for large $k$, so the gap $\Delta_{\mathrm{param}}$ of \cref{cor:floor} is not a small correction for independently trained nonlinear generators.

\FloatBarrier
\subsection{Heterogeneous Clients}
\label{app:fig-hetero}
\begin{figure}[!htbp]
\centering
\includegraphics[width=\textwidth]{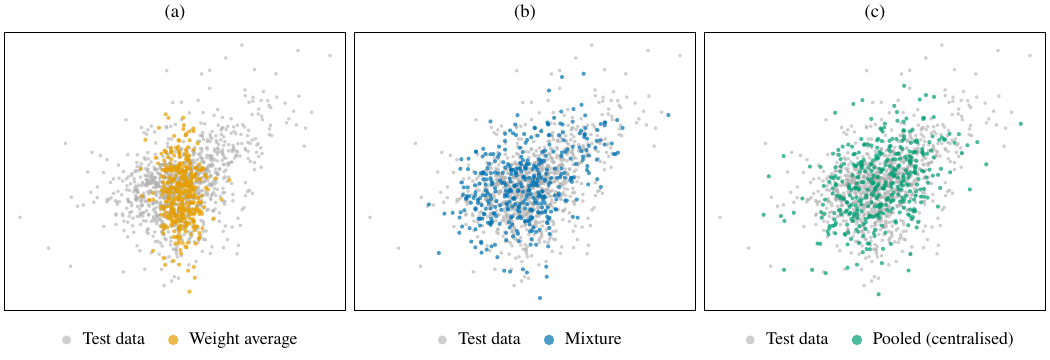}
\caption{Averaging versus mixing conflicting clients (CIFAR $d=64$, one class, projected onto the three mode centroids; gray: test data). (a) Weight average; (b) count-weighted mixture; (c) centralized training.}
\label{fig:anatomy}
\end{figure}

\begin{figure}[!htbp]
\centering
\begin{minipage}[t]{0.48\textwidth}
\centering
\includegraphics[width=\linewidth]{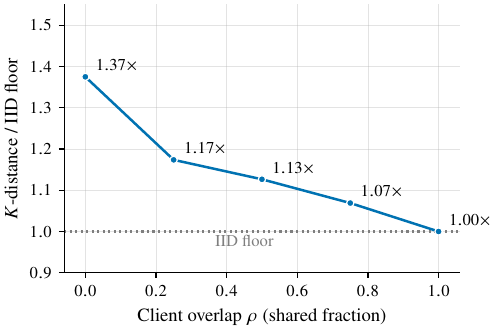}
\caption{$K$-distance between client heads, relative to its IID value, against the client overlap $\rho$. Rules based on it stay within 0.20 EMD of the oracle choice between averaging and mixing.}
\label{fig:overlap}
\end{minipage}\hfill
\begin{minipage}[t]{0.48\textwidth}
\centering
\includegraphics[width=\linewidth]{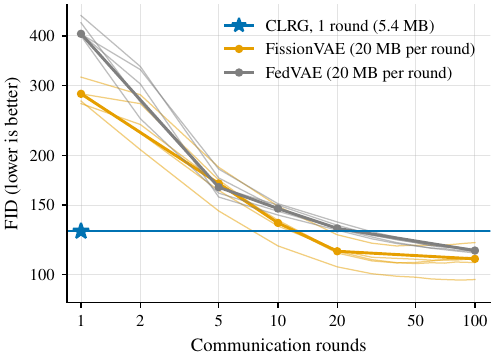}
\caption{One round of CLRG against multi-round federated VAEs (CIFAR; FID on log axes; thin lines: five data splits, thick: median). CLRG sends 5.4\,MB per client once; FissionVAE \citep{hu2025fissionvae} and FedVAE send 20\,MB per round.}
\label{fig:fission}
\end{minipage}
\end{figure}

When clients hold conflicting modes, the weight average collapses onto one mode while the count-weighted mixture composes all of them (\cref{fig:anatomy}). The $K$-distance between client heads decreases monotonically with client overlap and supports a near-oracle choice between averaging and mixing (\cref{fig:overlap}). Against multi-round federated VAEs, a single CLRG round outperforms their first rounds with one transmission (\cref{fig:fission}).

\FloatBarrier

\section{Additional Validation and Scope}
\label{app:repro}

\paragraph{Evaluation protocol.} EMD is computed by exact linear programming on held-out samples, FID and KID use fixed clean-FID sample sets, and all evaluation noise is fixed by a named seed, so every arm is compared on the same noise; GPU nondeterminism affects training only.

\paragraph{Independent replications.} Each of the four fully independent four-model merges at $d=64$, built from disjoint sets of models, improves pixel FID over its own members (\cref{tab:fidsep}). Federated results use three independent replications, and the mode-split experiments three data seeds.

\paragraph{Scope at ImageNet-100.} With 25 clients and 100 classes in SD-VAE latents, the one-round merge assembles all per-class heads exactly (\cref{thm:exact}) and passes a memorization audit. Quality, however, is limited by the data rather than by merging: with roughly a thousand samples per class in $d=1024$ the residual overfits, and even centralized training does not improve on the untrained reference, while the one-round merge matches the pooled model. Our quality claims therefore rest on the FFHQ experiments, and the scale claim on exact composition across 100 classes and 25 clients.

\paragraph{Communication.} A client transmits only its per-class heads, once and independently of its dataset size, together with the per-class moments; the frozen features are regenerated from the public seed and never transmitted (\cref{tab:params}). Multi-round FedAvg transmits a payload of the same size in every round.

\paragraph{Differential-privacy mechanism.} The Gaussian mechanism \citep{dwork2014algorithmic} is applied to the released per-class moments only (\cref{tab:privacy}). Per-class latents are clipped to twice the median class norm, the privacy budget is split evenly between the mean and the covariance with $\delta=10^{-5}$, and the noisy covariance is symmetrized and regularized. We report $\epsilon\in\{1,8\}$ over three noise draws; the trained heads are not privatized.

\paragraph{Shared seeds.} Standard generators with shared seeds merge on CIFAR at $d=64$ but still collapse on FFHQ (\cref{tab:seeds}); the corresponding claim in \cref{sec:mechanism} is therefore restricted to FFHQ.

\paragraph{Moments under label skew.} With each client's local moments, the Dirichlet partitions of \cref{tab:federated} do not compose in one round, whereas with shared moments they do. One-round composition under label skew therefore relies on the setup round for shared moments described in \cref{sec:compatibility}.

\paragraph{Nested clients.} With six clients, two per mode, clustering the heads in the $K$-metric recovers the mode structure, and averaging within clusters while mixing across them matches the pure mixture with half the stored heads. Clustering thus reduces the number of stored models rather than improving quality, since a mixture of $k$ noisy marginals also denoises at rate $1/k$.

\section{Broader Impact}
\label{app:impact}

Our method composes generative models trained by different parties in a single round without sharing data, which lowers the cost of collaborative generative modeling across institutions that cannot pool their data. The protocol releases only trained heads and per-class first- and second-order moments. The moments can be privatized at small cost (\cref{tab:privacy}), but the protocol is not end-to-end differentially private, and trained heads can leak membership \citep{shokri2017membership}. As with any generative model, easier aggregation could lower the cost of producing synthetic media; the construction itself adds no generative capability beyond the underlying model class. We report the regimes in which the method does not apply, namely label skew with local moments and high dimension-to-data ratios, to help scope its use.

\section{Notation}
\label{app:notation}

\begin{center}
\small
\begin{tabular}{ll}
\toprule
Symbol & Meaning \\
\midrule
$\gamma=\N(0,I_m)$; $d$ & noise measure on $\R^m$, $\varepsilon\sim\gamma$; sample (latent) dimension \\
$T$; $\tau$ & Brenier map; noise reparameterization with $\tau_\#\gamma=\gamma$ \\
$c\in[C]$; $\nu_c$ & class index; target distribution of class $c$ \\
$G_\theta,\ R,\ \phi$; $\lambda$ & generator, reference, frozen features of width $p$; ridge of the Bures reference \\
$W_c\in\R^{d\times p}$ & trained per-class linear head \\
$\mu_c,\Sigma_c,\sigma_c^2$; $\sigma^2$ & per-class data mean, covariance, total variance; member variance \\
$k$; $N$ & number of merged models or clients; independent runs per arm \\
$G_{\bar\theta}$; $\bar G_{\mathrm{fun}}$ & weight average; pointwise function average \\
$\mathcal H=L^2(\gamma;\R^d)$ & Hilbert space of square-integrable generators \\
$\rho_{ij},\ \bar\rho$ & pairwise / mean map correlation \\
$D_{ij},\ \bar D$ & normalized (centered) map distance, pairwise / mean \\
$\Delta_{\mathrm{param}}$ & parameterization gap $\|G_{\bar\theta}-\bar G_{\mathrm{fun}}\|_{L^2(\gamma)}$ \\
$\sigma_{\mathrm{wt}}$; $M$ & standard deviation kept by the weight average; Lipschitz constant of the Jacobian $J_\theta$ (\cref{prop:gap}) \\
$\Sigma_\xi,\ C_\xi$ & covariance and mean cross-covariance of client errors (\cref{prop:bagging}) \\
$K_c=\E_\varepsilon[\phi\phi^{\!\top}]$; $d_K$ & public feature Gram matrix; head distance $d_K^2=\tr[\Delta W_c\,K_c\,\Delta W_c^{\!\top}]$ \\
$\epsilon,\ \delta$ & differential-privacy budget \\
\bottomrule
\end{tabular}
\end{center}

\end{document}